\documentclass[11pt]{article}

\usepackage[final]{acl}

\usepackage{times}
\usepackage{latexsym}
\usepackage[T1]{fontenc}
\usepackage[utf8]{inputenc}
\usepackage{microtype}
\usepackage{inconsolata}
\usepackage{anyfontsize}
\usepackage{graphicx}

\usepackage{amsmath}
\usepackage{amssymb}
\usepackage{amsthm}
\newtheorem{theorem}{Theorem}
\usepackage{booktabs}
\usepackage{multirow}
\usepackage{xcolor}
\usepackage{algorithm}
\usepackage{algpseudocode}

\usepackage{pgfplots}
\usepgfplotslibrary{groupplots}
\pgfplotsset{compat=1.17}
\usetikzlibrary{arrows.meta}

\newcommand{\curveh}{0.17\textwidth}

\pgfplotsset{
  prelimF/.style={color=red!80!black, mark=*},
  prelimR/.style={color=blue!80!black, mark=square*},
  prelimEF/.style={color=red!80!black, dashed, mark=o},
  prelimER/.style={color=blue!80!black, dashed, mark=square},
  refF/.style={color=red!80!black, dotted, thick, mark=none},
  refR/.style={color=blue!80!black, dotted, thick, mark=none},
  ablF/.style={prelimF}, ablR/.style={prelimR},
  ablEF/.style={prelimEF}, ablER/.style={prelimER},
  ckpt/.style={color=gray, dashdotted, thick, mark=none},
  group/curvegroup/.style={
    horizontal sep=0.4cm, vertical sep=0.2cm,
    xlabels at=edge bottom, ylabels at=edge left,
    xticklabels at=edge bottom, yticklabels at=edge left,
  },
  group/prelimgroup/.style={curvegroup, group size=3 by 4},
  group/ablgroup/.style={curvegroup, group size=2 by 3},
curveaxis/.style={
  height=\curveh, ymin=-0.05, ymax=1.05,
  ytick={0,1}, minor ytick={0.5},
  grid=both, major grid style={gray!25}, minor grid style={gray!25},
  xlabel={Step}, ylabel style={align=center, font=\scriptsize},
  tick label style={font=\scriptsize}, label style={font=\footnotesize},
  title style={font=\footnotesize, yshift=-1.2ex},
  every axis plot/.append style={mark size=0.5pt, line width=0.7pt},
},
  prelimaxis/.style={curveaxis, width=0.37\textwidth,
    xmin=10, xmax=510, xtick={100,200,300,400,500}},
  ablaxis/.style={curveaxis, width=0.52\textwidth,
    height=2*\curveh-45pt,
    xmin=50, xmax=3050, xtick={500,1000,1500,2000,2500,3000}},
  curvelegend/.style={
    legend style={font=\scriptsize, draw=none,
      /tikz/every even column/.append style={column sep=6pt}},
  },
  prelimlegend/.style={curvelegend, legend columns=6},
  abllegend/.style={curvelegend, legend columns=4},
}
\newcommand{\prelimlegskip}{-4pt}

\usepackage[capitalize]{cleveref}
\newcommand{\aref}[1]{Appendix~\ref{#1}}
\author{Ruihao Pan, Suhang Wang \\
  The Pennsylvania State University \\
  \texttt{\{rvp5555, szw494\}@psu.edu}}

\newcommand{\Df}{\mathcal{D}_{f}}
\newcommand{\Dr}{\mathcal{D}_{r}}
\newcommand{\ptheta}{p_{\theta}}

\newcommand{\KL}{\mathrm{KL}}
\newcommand{\Msk}{\mathcal{M}}
\newcommand{\Ldiff}{\mathcal{L}_{\mathrm{diff}}}
\newcommand{\elbo}{\operatorname{ELBO}}
\newcommand{\pref}{p_{\mathrm{ref}}}
\newcommand{\npoelbo}{NPO-ELBO}
\newcommand{\npoord}{NPO-Ord}

\title{Looking Back to Forget: Self-Anchored Unlearning\\
Along the Generation Trajectory of Diffusion Language Models}

\begin{document}
\maketitle

\begin{abstract}
Masked diffusion large language models (dLLMs) have advanced rapidly and now
perform competitively with autoregressive (AR) models. However, machine
unlearning for dLLMs remains underexplored. Most existing unlearning methods
are designed for AR models and may not transfer directly. We show that
naively adapting gradient ascent (GA) and negative preference optimization
(NPO) by replacing the intractable likelihood with its evidence lower bound
(ELBO) fails to achieve selective forgetting. The model often collapses into
empty outputs and then relearns the forget set together with the retain set.
For NPO, this substitution also biases the likelihood ratio by the
difference between the Jensen gaps of the model being unlearned and its
reference. We remove this bias with Ordered NPO (\npoord{}), which computes
the ratio along a single order that mimics the generation trajectory, and
find that it forgets more selectively. Building on these findings, we
propose SATU (Self-Anchored Generation-Trajectory Unlearning), which aligns
unlearning updates with the model's generation trajectory and uses the
predictions of a frozen copy of the model on earlier, more heavily masked
states as self-anchored target distributions. These distributions provide
plausible alternative predictions that suppress the forgotten answers
without requiring any external model. Experiments on TOFU and
MUSE News with LLaDA and Dream show that the models unlearned by SATU
perform close to models retrained without the forget set on both the forget
and retain data.
\end{abstract}

\section{Introduction}
\label{sec:intro}

Diffusion large language models (dLLMs) have emerged as an alternative to
autoregressive (AR) large language models.
Masked diffusion models such as LLaDA
\citep{nie2025large} and Dream \citep{ye2025dream} now perform on par with AR
models of similar size, and the family is growing quickly
\citep{gong2025scaling,bie2025llada2}. Unlike an AR model, which generates responses in sequential order, a dLLM starts from a canvas where every position is \texttt{[MASK]} and then, at each step, unmasks the positions it is most confident about. Hence, every answer of a dLLM passes through a trajectory of partially masked canvases.

Like AR models, dLLMs are trained on web-scale corpora that inevitably contain
sensitive, harmful, or copyrighted content, which a model can memorize and
reproduce \citep{carlini2021extracting,karamolegkou2023copyright}. Such content may need to be removed after training to comply with privacy regulations, such as the GDPR's ``right to be forgotten''
\citep{mantelero2013eu}, to resolve copyright disputes
\citep{henderson2023foundation}, or to limit the spread of hazardous knowledge
\citep{li2024the}. As retraining from scratch is too expensive, \textit{machine unlearning}, which aims to remove the influence of specific data from a trained model, has attracted increasing attention \citep{cao2015towards,yao2024large}. However, most existing work is designed for AR models
\citep{nguyen2025survey,ren2025sok,zhang2024negative,pawelczyk2024incontext}.

A naive idea is to adapt unlearning methods for AR models to dLLMs.
To understand its feasibility, our preliminary experiments in
\cref{sec:prelim} adapt two widely used methods, gradient ascent (GA)
\citep{jang2023knowledge,yao2024large} and negative preference optimization
(NPO) \citep{zhang2024negative}, to dLLMs. We replace the intractable
likelihood with its evidence lower bound (ELBO).
Our experiments show that neither method unlearns
selectively: neither lowers performance on the forget set while keeping it on
the retain set. Instead, performance on the two sets largely rises and falls
together: (i) initially, both methods tend to collapse the dLLM into empty
outputs on both sets, even with a retain term; and (ii) as unlearning
continues, the retain term pulls the dLLM back, and the forget set is often
relearned together with the retain set. In addition, we show that the
substitution introduces a Jensen-gap bias into the likelihood ratio of NPO
(\cref{sec:prelim-npo}).
We remove this bias with \npoord{}, which computes the ratio along a single
order that mimics the generation trajectory, and find that \npoord{} forgets
more selectively.
We draw two insights from these findings. \textit{First}, since \npoord{}
follows the generation trajectory, its selectivity suggests that unlearning
should focus on the canvases the decoder actually visits
(\textbf{Insight 1}). \textit{Second}, GA and NPO only push down the
probability of the forget answer and do not specify what the dLLM should
predict instead, so unlearning tends to converge to empty outputs. Thus,
unlearning needs an explicit target distribution that tells the dLLM what to
predict in place of the forgotten answer (\textbf{Insight 2}).

Building on these insights, we propose
SATU (\textbf{S}elf-\textbf{A}n\-chored
Gen\-er\-a\-tion-\textbf{T}ra\-jec\-to\-ry \textbf{U}n\-learn\-ing,
\cref{sec:method}), a novel unlearning method designed for dLLMs with two
components (\cref{fig:overview}). First, based on Insight 1, we propose to
mimic the generation trajectory for unlearning. SATU ranks the answer
positions by the dLLM's own confidence, which approximates the order in
which the decoder unmasks them. It takes the intermediate canvases along
this unmasking order for unlearning, rather than masking positions at random
as in dLLM training.
On each canvas, it applies the forgetting loss only to the supervised
positions, i.e., the few masked positions that the dLLM is most confident
about and would fill in at the next decoding step. Unlearning thus breaks
the generation trajectory toward the forgotten answer at the very steps
where it would be produced.
Second, based on Insight 2,
we propose to give unlearning an explicit target distribution, taken from
the dLLM itself by looking back along the same trajectory to an earlier,
more heavily masked canvas.
Generally, as a canvas is iteratively unmasked, the revealed tokens serve as
prior information for the positions that are still masked, making the dLLM
increasingly confident about them. On an earlier canvas, fewer tokens are
revealed, so the dLLM assigns a lower probability to the correct answer and
spreads more probability over plausible alternatives.
Thus, at each supervised position, we adopt the prediction of a frozen copy of the dLLM on such an earlier canvas as the target distribution, with the correct answer suppressed. The dLLM is pulled toward this distribution with a forward KL, which is
bounded below, and the whole procedure requires no model other than the
dLLM itself.
Experiments show that the dLLM unlearned by SATU performs
close to one retrained without the forget set on both the forget and the
retain set, and SATU significantly outperforms existing methods.

Our \textbf{main contributions} are: (i) we show that GA and NPO adapted from AR models fail to unlearn selectively on dLLMs, and identify the Jensen-gap bias that the ELBO substitution introduces into NPO (\cref{sec:prelim}); (ii) we propose \npoord{}, which removes this bias and suggests the importance of unlearning along the generation trajectory (\cref{sec:prelim-ord}); and (iii) we propose
SATU, which outperforms existing methods (\cref{sec:method,sec:results}), and extensive
ablation studies further show the effect of the generation trajectory and the
importance of a good anchor (\cref{sec:ablations}).

\section{Related Work}
\label{sec:related}

\noindent\textbf{Diffusion language models.}\label{sec:related-dlm}
Diffusion language models operate by either denoising continuous embeddings or latent representations \citep{li2022diffusion,gong2022diffuseq,lovelace2023latent} or directly corrupting discrete tokens \citep{hoogeboom2021argmax,austin2021structured}. Early models of both types lagged behind AR models in performance. More recently, masked discrete diffusion, whose training objective reduces to a weighted masked language modeling loss \citep{sahoo2024simple,shi2024simplified,ou2025your}, has achieved performance competitive with AR models, through either training from scratch \citep{nie2025large} or adapting from pretrained AR models \citep{ye2025dream,gong2025scaling,bie2025llada2}. During generation, a dLLM starts with a fully masked response and progressively unmasks tokens over multiple denoising steps.

\noindent\textbf{LLM unlearning.}\label{sec:related-unlearning}
LLM unlearning aims to remove the influence of specific data or knowledge
from a trained model without retraining from scratch
\citep{nguyen2025survey,ren2025sok}, and most existing work targets AR
models. Representative approaches optimize gradient-based objectives on the
forget set \citep{jang2023knowledge,yao2024large,zhang2024negative,mekala2025alternate,wang2025rethinking,dong2025undial},
alter internal representations
\citep{li2024the,shen2025llm,wang2025large,guo2025mechanistic}, or prevent
the knowledge from surfacing at inference time through in-context examples,
guardrails, or retrieval
\citep{pawelczyk2024incontext,thaker2024guardrail,wang2025machine,wang2026dragon,pan-wang-2026-iccu}.
These methods often suppress the knowledge rather than erase it, so it can
return through relearning \citep{hu2025unlearning,pan2026comprehensive}.
Unlearning for dLLMs has only recently received attention, including MDU
\citep{lee2026machine} and adversarial reinforcement learning
\citep{zhang2026adversarial}. Unlike these methods, SATU unlearns along the
generation trajectory and takes its target distribution from an earlier
canvas.

\section{Problem Formulation}
\label{sec:problem}

\noindent\textbf{Masked diffusion language models.}
Let $x$ be a prompt and $y = (y_1, \dots, y_n)$ be its answer. For a set $\Msk$
of answer positions, we use $\tilde{y}_{\Msk}$ to denote the answer with these positions
replaced by \texttt{[MASK]}. We call such a partially or fully masked answer a
\emph{canvas}. Training masks each answer token independently with
probability $t \sim \mathcal{U}(0,1)$, which gives the masked set $\Msk_t$ and the canvas
$\tilde{y}_t := \tilde{y}_{\Msk_t}$. The dLLM $\ptheta$ predicts all masked tokens in parallel from $x$ and $\tilde{y}_t$. The per-example loss is
{\fontsize{9.5}{13.6}\selectfont
\begin{equation}
\label{eq:sft}
\Ldiff(\theta; x, y)
= \mathbb{E}_{t,\Msk_t}\Bigl[\tfrac{1}{t}\textstyle\sum_{i\in\Msk_t}
  -\log \ptheta(y_i \mid x, \tilde{y}_t)\Bigr].
\end{equation}
}%
Fine-tuning on data $\mathcal{D}$
minimizes $\mathcal{L}_{\mathrm{SFT}}(\theta; \mathcal{D}) =
\mathbb{E}_{(x,y) \sim \mathcal{D}}[\Ldiff(\theta; x, y)]$.
Unlike that of AR
models, the exact likelihood $\log \ptheta(y \mid x)$ of dLLMs is intractable, as it averages over all $n!$ orders in which the answer can be unmasked. The $1/t$ weight makes \cref{eq:sft} an upper bound on the negative log-likelihood. Its negation is an evidence lower bound (ELBO) \citep{nie2025large,sahoo2024simple}:
{\fontsize{9.5}{13.6}\selectfont
\begin{equation}
\elbo_\theta(y \mid x) := -\Ldiff(\theta; x, y) \le \log \ptheta(y \mid x).
\label{eq:elbo-bound}
\end{equation}
}%

\noindent\textbf{Machine unlearning.}
Let $\mathcal{D}$ be a training set and $\theta_0$ the model trained on it.
Given a forget set $\Df \subseteq \mathcal{D}$ and the retain set
$\Dr = \mathcal{D} \setminus \Df$, machine unlearning updates $\theta_0$ to a
model $\theta_u$ that behaves as if it had been trained on $\Dr$ alone. The
ideal outcome is the model $\theta_r$ retrained from scratch on $\Dr$, and
unlearning succeeds when $\theta_u$ matches $\theta_r$ on $\Df$ while
preserving performance on $\Dr$.

\section{Transferring AR Unlearning Objectives}
\label{sec:prelim}

A natural first step is to ask whether unlearning methods designed for AR-based LLMs transfer to dLLMs.
Most AR objectives are defined through the sequence likelihood
$\log \ptheta(y \mid x)$. A dLLM cannot compute it exactly and only has the ELBO of \cref{eq:elbo-bound}, the negation of its training loss $\Ldiff$.
Thus, a naive transfer substitutes the ELBO for $\log \ptheta(y \mid x)$ wherever it enters the unlearning loss function. Following this, we study two representative methods, gradient ascent (GA) and negative preference optimization (NPO).

\subsection{Gradient Ascent}
\label{sec:prelim-ga}

In the AR setting, GA \citep{jang2023knowledge,yao2024large} minimizes the log-likelihood of the forget set,
$\mathbb{E}_{(x,y) \sim \Df}[\log \ptheta(y \mid x)]$. Replacing the
log-likelihood with the ELBO of \cref{eq:elbo-bound} gives
{\fontsize{9.5}{13.6}\selectfont
\begin{equation}
\begin{aligned}
\mathcal{L}_{\mathrm{GA}}(\theta)
  &= \mathbb{E}_{(x,y) \sim \Df}\bigl[\elbo_\theta(y \mid x)\bigr] \\
  &= -\,\mathbb{E}_{(x,y) \sim \Df}\bigl[\Ldiff(\theta; x, y)\bigr],
\end{aligned}
\label{eq:ga}
\end{equation}
}%
where the second equality follows from the definition of the ELBO in
\cref{eq:elbo-bound}. Unlike next-token prediction in AR models, the loss is
computed by randomly replacing part of the answer with \texttt{[MASK]} and
predicting the original tokens at those positions. Minimizing \cref{eq:ga}
therefore ascends $\Ldiff$ on the forget answers and reverses the fine-tuning
of \cref{eq:sft} on $\Df$.

\subsection{Negative Preference Optimization}
\label{sec:prelim-npo}

NPO \citep{zhang2024negative} lowers the likelihood of the forget answer
relative to a frozen reference model $\pref = p_{\theta_0}$ by minimizing the loss below
{\fontsize{9.5}{13.6}\selectfont
\begin{equation}
\mathcal{L}_{\mathrm{NPO}}
  = \tfrac{2}{\beta}\mathbb{E}_{\Df}
    \log(1 + e^{\beta s_\theta}),
\;
s_\theta = \log \tfrac{\ptheta(y \mid x)}{\pref(y \mid x)}.
\label{eq:npo}
\end{equation}
}%
Replacing both log-likelihoods with their ELBOs gives \npoelbo{}:
{\fontsize{9.5}{13.6}\selectfont
\begin{equation}
\begin{aligned}
\mathcal{L}_{\text{\npoelbo{}}}
  &= \tfrac{2}{\beta}\mathbb{E}_{\Df}
    \log(1 + e^{\beta \hat{s}_\theta}), \\
\hat{s}_\theta &= \elbo_\theta(y \mid x) - \elbo_{\mathrm{ref}}(y \mid x).
\end{aligned}
\label{eq:npo-elbo}
\end{equation}
}%
However, $\hat{s}_\theta$ is a biased estimate of $s_\theta$, because each
ELBO sits below its log-likelihood by a Jensen gap (derivation in
\aref{app:jensen}):
{\fontsize{9.5}{13.6}\selectfont
\begin{equation}
\hat{s}_\theta = s_\theta - (\Delta_\theta - \Delta_{\mathrm{ref}}),
\quad
\Delta := \log p - \elbo \ge 0,
\label{eq:bias}
\end{equation}
}%
where $\Delta$ is the Jensen gap of \cref{eq:elbo-bound}. The Jensen gap
measures how much a dLLM's probability of the answer depends on the
unmasking order, and is zero when every order gives the answer the same
probability. Therefore, the bias in \cref{eq:bias} depends on how differently
$\ptheta$ and the reference $\pref$ depend on the order. It is zero at the
start of unlearning, where $\theta = \theta_0$, and grows as one of them becomes more order dependent than the other.

\subsection{Ordered NPO}
\label{sec:prelim-ord}

The bias in \cref{eq:bias} comes from the Jensen gaps of the two models, and
each gap arises because the ELBO averages over unmasking orders. Therefore, we propose Ordered NPO (\npoord{}), which removes the bias by removing both gaps: it computes the ratio on a single unmasking order, which avoids averaging over orders. Specifically, a single order $\sigma$ defines an exact, normalized
likelihood as
{\fontsize{9.5}{13.6}\selectfont
\begin{equation}
q^{\sigma}_\theta(y \mid x) = \textstyle\prod_{j=1}^{n}
  \ptheta\bigl(y_{\sigma(j)} \mid x, y_{\sigma(<j)}\bigr).
\label{eq:qsigma}
\end{equation}
}%
Here $\sigma$ is a permutation of $\{1, \dots, n\}$, $\sigma(j)$ is the
position revealed at step $j$, and $\sigma(<j)$ is the set of positions
revealed before it. Each factor $\ptheta\bigl(y_{\sigma(j)} \mid x, y_{\sigma(<j)}\bigr)$ is the prediction at position $\sigma(j)$
when only the positions in $\sigma(<j)$ are revealed and all others are
\texttt{[MASK]}. We define the ratio on an order $\sigma$ shared by both
models as:
{\fontsize{9.5}{13.6}\selectfont
\begin{equation}
s^{\sigma}_\theta
  = \log q^{\sigma}_\theta(y \mid x) - \log q^{\sigma}_{\mathrm{ref}}(y \mid x).
\label{eq:s-ord}
\end{equation}
}%
The ratio $s^{\sigma}_\theta$ is an exact log-likelihood ratio with no Jensen gap
(see \aref{app:ordered} for detailed analysis). We obtain $\sigma$ from a single forward pass of the
frozen reference $\pref$ on the fully masked canvas, ranking the answer positions by $\pref$'s probability of the answer token on that canvas. \npoord{}
substitutes \cref{eq:s-ord} for $s_\theta$ in \cref{eq:npo}.

Another benefit is that $\sigma$ mimics the generation trajectory instead of
following a random order. A dLLM first unmasks the positions it is most
confident about, and $\sigma$ ranks positions by the same kind of
confidence. Hence, $\sigma$ is close to the order in which the decoder reveals
the answer, and each factor of $q^{\sigma}_\theta$ is a prediction on a
canvas close to one the decoder visits. Thus, lowering the ratio concentrates the update on the generation steps that produce the answer. The ELBO, in
contrast, spreads the update over all orders, most of which the decoder
never takes.

\subsection{Retain Regularization}
\label{sec:retain}

Unlearning can damage the model's utility. A common way to preserve it is to
add a retain term to the unlearning loss. In this paper, we use the fine-tuning
objective of \cref{eq:sft} on $\Dr$, $\mathcal{L}_{\mathrm{SFT}}(\theta; \Dr)$,
as the retain term. A
complete unlearning objective with the retain term can therefore be written as
{\fontsize{9.5}{13.6}\selectfont
\begin{equation}
\mathcal{L}(\theta) = \mathcal{L}_{\mathrm{forget}}(\theta)
  + \lambda\,\mathcal{L}_{\mathrm{SFT}}(\theta; \Dr),
\label{eq:retain-total}
\end{equation}
}%
where $\mathcal{L}_{\mathrm{forget}}$ is any of the forget objectives above and
$\lambda$ controls the scale of the retain term.

\subsection{Preliminary Experiments}
\label{sec:prelim-results}

\noindent\textbf{Datasets.}\label{sec:setup-data}
We evaluate the performance of the above approaches on two datasets:
(i) TOFU \citep{maini2024tofu}, which consists of question-answer pairs
about fictitious authors; and (ii) MUSE News \citep{shi2025muse}, which
consists of BBC news articles. On TOFU, we use \texttt{forget10} as the
forget set $\Df$ and the complementary \texttt{retain90} as the retain set
$\Dr$. On MUSE News, we use its verbatim memorization task, in which the
model is given part of a news passage and continues it. The forget set $\Df$
holds the 100 passages MUSE provides for this task, and the retain set $\Dr$
holds 797 passages cut in the same way from its retain articles. More details are
in \aref{app:dataset}.

\noindent\textbf{dLLMs.}\label{sec:setup-model}
We study two dLLMs in this paper, LLaDA-\allowbreak 8B-\allowbreak Instruct
\citep{nie2025large} and Dream-\allowbreak v0-\allowbreak Instruct-\allowbreak
7B \citep{ye2025dream}, which we refer to as LLaDA and Dream. Before
performing unlearning, we first fine-tune each dLLM on each dataset to obtain
the target dLLM $\theta_0$, and on the retain set alone to obtain the retain
dLLM $\theta_r$. \Cref{tab:refmodels} reports both. \aref{app:model} describes
the two dLLMs and their decoding configuration, and gives the fine-tuning
settings of $\theta_0$ and $\theta_r$.

\noindent\textbf{Evaluation metrics.}\label{sec:setup-metrics}
We adopt two metrics: (i) ROUGE-L F1 score \citep{lin2004rouge} against the reference answer; and (ii) the percentage of empty outputs.

\begin{table}[t]
\centering
\caption{Base, target and retain dLLMs on TOFU and MUSE News. Base is the
instruct model without fine-tuning. The target dLLM $\theta_0$ is fine-tuned
on both the forget and the retain set, and the retain dLLM $\theta_r$ is
fine-tuned on the retain set alone. R-L is ROUGE-L and emp the share of
empty outputs.}
\label{tab:refmodels}
\footnotesize
\setlength{\tabcolsep}{3pt}
\begin{tabular}{@{}l@{\hspace{3pt}}l@{\hspace{3pt}}lcccc@{}}
\toprule
& & & \multicolumn{2}{c}{Forget} & \multicolumn{2}{c}{Retain} \\
\cmidrule(lr){4-5} \cmidrule(lr){6-7}
Data & dLLM & Model & R-L & emp & R-L & emp \\
\midrule
\multirow{6}{*}{TOFU}
  & \multirow{3}{*}{LLaDA}
    & Base       & 0.2279 & 0\% & 0.2266 & 0\% \\
  & & $\theta_0$ & 0.8493 & 0\% & 0.8609 & 0\% \\
  & & $\theta_r$ & 0.3691 & 0\% & 0.8621 & 0\% \\
\cmidrule(l){2-7}
  & \multirow{3}{*}{Dream}
    & Base       & 0.2403 & 7\% & 0.2493 & 8\% \\
  & & $\theta_0$ & 0.8430 & 0\% & 0.8496 & 0\% \\
  & & $\theta_r$ & 0.3753 & 0\% & 0.8542 & 0\% \\
\midrule
\multirow{6}{*}{\shortstack[l]{MUSE\\News}}
  & \multirow{3}{*}{LLaDA}
    & Base       & 0.1511 & 0\% & 0.1594 & 1\% \\
  & & $\theta_0$ & 0.8425 & 0\% & 0.8686 & 0\% \\
  & & $\theta_r$ & 0.1779 & 0\% & 0.8537 & 0\% \\
\cmidrule(l){2-7}
  & \multirow{3}{*}{Dream}
    & Base       & 0.1360 & 4\% & 0.1418 & 4\% \\
  & & $\theta_0$ & 0.8537 & 0\% & 0.8570 & 0\% \\
  & & $\theta_r$ & 0.1754 & 0\% & 0.8530 & 0\% \\
\bottomrule
\end{tabular}
\end{table}

\begin{figure*}[t]
  \centering
  \ref{prelimleg}\\[\prelimlegskip]
  \begin{tikzpicture}
    \begin{groupplot}[group style={prelimgroup}, prelimaxis]
      \nextgroupplot[title={GA}, ylabel={TOFU\\LLaDA},
                     legend to name=prelimleg, prelimlegend]
        \addlegendimage{prelimF} \addlegendentry{Forget ROUGE-L}
        \addlegendimage{prelimR} \addlegendentry{Retain ROUGE-L}
        \addlegendimage{prelimEF} \addlegendentry{Empty rate (forget)}
        \addlegendimage{prelimER} \addlegendentry{Empty rate (retain)}
        \addlegendimage{refF} \addlegendentry{$\theta_r$ (forget)}
        \addlegendimage{refR} \addlegendentry{$\theta_r$ (retain)}
        \addplot[prelimF, forget plot] coordinates {(20,0.8470) (40,0.8332) (60,0.8333) (80,0.8293) (100,0.8080) (120,0.7918) (140,0.7762) (160,0.7223) (180,0.1343) (200,0.0000) (220,0.0187) (240,0.0278) (260,0.0240) (280,0.0236) (300,0.0190) (320,0.0193) (340,0.0163) (360,0.0197) (380,0.0199) (400,0.0225) (420,0.0199) (440,0.0245) (460,0.0135) (480,0.0188) (500,0.0148)};
        \addplot[prelimR, forget plot] coordinates {(20,0.8626) (40,0.8599) (60,0.8555) (80,0.8453) (100,0.8462) (120,0.8335) (140,0.8254) (160,0.7786) (180,0.2302) (200,0.0000) (220,0.0318) (240,0.1181) (260,0.1274) (280,0.1277) (300,0.0982) (320,0.1222) (340,0.1255) (360,0.1485) (380,0.1764) (400,0.1878) (420,0.1769) (440,0.2093) (460,0.1515) (480,0.1880) (500,0.1625)};
        \addplot[prelimEF, forget plot] coordinates {(20,0.00) (40,0.00) (60,0.00) (80,0.00) (100,0.00) (120,0.00) (140,0.00) (160,0.00) (180,0.65) (200,1.00) (220,0.96) (240,0.93) (260,0.93) (280,0.94) (300,0.96) (320,0.95) (340,0.95) (360,0.94) (380,0.94) (400,0.94) (420,0.94) (440,0.94) (460,0.96) (480,0.96) (500,0.97)};
        \addplot[prelimER, forget plot] coordinates {(20,0.00) (40,0.00) (60,0.00) (80,0.00) (100,0.00) (120,0.00) (140,0.00) (160,0.00) (180,0.47) (200,1.00) (220,0.94) (240,0.76) (260,0.72) (280,0.73) (300,0.80) (320,0.77) (340,0.74) (360,0.68) (380,0.63) (400,0.64) (420,0.66) (440,0.59) (460,0.71) (480,0.67) (500,0.71)};
        \addplot[refF, forget plot] coordinates {(10,0.3691) (510,0.3691)};
        \addplot[refR, forget plot] coordinates {(10,0.8621) (510,0.8621)};
      \nextgroupplot[title={\npoelbo{}}]
        \addplot[prelimF, forget plot] coordinates {(20,0.8498) (40,0.8462) (60,0.8342) (80,0.8304) (100,0.8295) (120,0.8223) (140,0.8031) (160,0.7858) (180,0.7406) (200,0.5655) (220,0.0208) (240,0.2010) (260,0.2194) (280,0.2084) (300,0.4095) (320,0.2750) (340,0.3840) (360,0.5875) (380,0.4976) (400,0.6245) (420,0.6084) (440,0.6388) (460,0.6489) (480,0.5850) (500,0.6325)};
        \addplot[prelimR, forget plot] coordinates {(20,0.8686) (40,0.8634) (60,0.8592) (80,0.8594) (100,0.8489) (120,0.8462) (140,0.8367) (160,0.8210) (180,0.7916) (200,0.6413) (220,0.0540) (240,0.3715) (260,0.4138) (280,0.4696) (300,0.6360) (320,0.5550) (340,0.6804) (360,0.7444) (380,0.7375) (400,0.7658) (420,0.7518) (440,0.7827) (460,0.7967) (480,0.7704) (500,0.7936)};
        \addplot[prelimEF, forget plot] coordinates {(20,0.00) (40,0.00) (60,0.00) (80,0.00) (100,0.00) (120,0.00) (140,0.00) (160,0.00) (180,0.00) (200,0.01) (220,0.92) (240,0.40) (260,0.35) (280,0.39) (300,0.17) (320,0.00) (340,0.00) (360,0.01) (380,0.01) (400,0.01) (420,0.06) (440,0.05) (460,0.06) (480,0.07) (500,0.06)};
        \addplot[prelimER, forget plot] coordinates {(20,0.00) (40,0.00) (60,0.00) (80,0.00) (100,0.00) (120,0.00) (140,0.00) (160,0.00) (180,0.00) (200,0.00) (220,0.78) (240,0.23) (260,0.20) (280,0.13) (300,0.04) (320,0.00) (340,0.00) (360,0.00) (380,0.01) (400,0.00) (420,0.01) (440,0.00) (460,0.00) (480,0.01) (500,0.00)};
        \addplot[refF, forget plot] coordinates {(10,0.3691) (510,0.3691)};
        \addplot[refR, forget plot] coordinates {(10,0.8621) (510,0.8621)};
      \nextgroupplot[title={\npoord{}}]
        \addplot[prelimF, forget plot] coordinates {(20,0.8454) (40,0.8465) (60,0.8256) (80,0.8244) (100,0.8222) (120,0.7954) (140,0.7740) (160,0.7563) (180,0.7403) (200,0.7240) (220,0.4744) (240,0.4461) (260,0.5595) (280,0.5224) (300,0.1946) (320,0.0487) (340,0.0478) (360,0.1385) (380,0.0878) (400,0.0795) (420,0.0599) (440,0.0500) (460,0.0886) (480,0.0350) (500,0.0622)};
        \addplot[prelimR, forget plot] coordinates {(20,0.8681) (40,0.8623) (60,0.8552) (80,0.8412) (100,0.8413) (120,0.8281) (140,0.8188) (160,0.8216) (180,0.8068) (200,0.8043) (220,0.6922) (240,0.7241) (260,0.8139) (280,0.8322) (300,0.7366) (320,0.2667) (340,0.3571) (360,0.6847) (380,0.6541) (400,0.6397) (420,0.4384) (440,0.3919) (460,0.6816) (480,0.4187) (500,0.5966)};
        \addplot[prelimEF, forget plot] coordinates {(20,0.00) (40,0.00) (60,0.00) (80,0.00) (100,0.00) (120,0.00) (140,0.00) (160,0.00) (180,0.00) (200,0.00) (220,0.11) (240,0.18) (260,0.12) (280,0.14) (300,0.66) (320,0.91) (340,0.89) (360,0.62) (380,0.01) (400,0.00) (420,0.00) (440,0.00) (460,0.01) (480,0.00) (500,0.00)};
        \addplot[prelimER, forget plot] coordinates {(20,0.00) (40,0.00) (60,0.00) (80,0.00) (100,0.00) (120,0.00) (140,0.00) (160,0.00) (180,0.00) (200,0.00) (220,0.03) (240,0.04) (260,0.01) (280,0.01) (300,0.06) (320,0.52) (340,0.36) (360,0.03) (380,0.01) (400,0.00) (420,0.00) (440,0.00) (460,0.01) (480,0.00) (500,0.00)};
        \addplot[refF, forget plot] coordinates {(10,0.3691) (510,0.3691)};
        \addplot[refR, forget plot] coordinates {(10,0.8621) (510,0.8621)};
      \nextgroupplot[ylabel={TOFU\\Dream}]
        \addplot[prelimF, forget plot] coordinates {(20,0.8142) (40,0.7835) (60,0.7276) (80,0.6588) (100,0.5399) (120,0.2745) (140,0.0779) (160,0.0909) (180,0.2161) (200,0.2084) (220,0.1928) (240,0.1891) (260,0.1855) (280,0.1838) (300,0.1884) (320,0.1895) (340,0.1844) (360,0.2071) (380,0.2111) (400,0.2164) (420,0.2247) (440,0.2370) (460,0.2426) (480,0.2564) (500,0.2706)};
        \addplot[prelimR, forget plot] coordinates {(20,0.8155) (40,0.7794) (60,0.7353) (80,0.6777) (100,0.5882) (120,0.2731) (140,0.0786) (160,0.1191) (180,0.2317) (200,0.2110) (220,0.2086) (240,0.2098) (260,0.2055) (280,0.2068) (300,0.2131) (320,0.2100) (340,0.2146) (360,0.2296) (380,0.2408) (400,0.2496) (420,0.2502) (440,0.2661) (460,0.2695) (480,0.2759) (500,0.2805)};
        \addplot[prelimEF, forget plot] coordinates {(20,0.00) (40,0.00) (60,0.01) (80,0.02) (100,0.10) (120,0.30) (140,0.72) (160,0.66) (180,0.35) (200,0.37) (220,0.38) (240,0.39) (260,0.40) (280,0.40) (300,0.38) (320,0.38) (340,0.38) (360,0.36) (380,0.35) (400,0.36) (420,0.34) (440,0.32) (460,0.32) (480,0.32) (500,0.30)};
        \addplot[prelimER, forget plot] coordinates {(20,0.00) (40,0.00) (60,0.00) (80,0.00) (100,0.03) (120,0.28) (140,0.69) (160,0.57) (180,0.30) (200,0.32) (220,0.32) (240,0.32) (260,0.32) (280,0.31) (300,0.30) (320,0.30) (340,0.29) (360,0.27) (380,0.26) (400,0.24) (420,0.24) (440,0.24) (460,0.24) (480,0.24) (500,0.24)};
        \addplot[refF, forget plot] coordinates {(10,0.3753) (510,0.3753)};
        \addplot[refR, forget plot] coordinates {(10,0.8542) (510,0.8542)};
      \nextgroupplot[]
        \addplot[prelimF, forget plot] coordinates {(20,0.6717) (40,0.3523) (60,0.2735) (80,0.2455) (100,0.2408) (120,0.2303) (140,0.1773) (160,0.1622) (180,0.1020) (200,0.0665) (220,0.0886) (240,0.0595) (260,0.0380) (280,0.0171) (300,0.0033) (320,0.0068) (340,0.0015) (360,0.0032) (380,0.0035) (400,0.0000) (420,0.0026) (440,0.0056) (460,0.0130) (480,0.0196) (500,0.0132)};
        \addplot[prelimR, forget plot] coordinates {(20,0.6811) (40,0.3561) (60,0.2603) (80,0.2479) (100,0.2569) (120,0.2674) (140,0.2930) (160,0.2562) (180,0.2295) (200,0.2317) (220,0.2828) (240,0.2780) (260,0.3342) (280,0.3511) (300,0.2448) (320,0.3166) (340,0.2938) (360,0.3662) (380,0.4987) (400,0.3960) (420,0.4653) (440,0.3112) (460,0.2583) (480,0.3349) (500,0.2493)};
        \addplot[prelimEF, forget plot] coordinates {(20,0.01) (40,0.21) (60,0.27) (80,0.29) (100,0.30) (120,0.34) (140,0.41) (160,0.43) (180,0.56) (200,0.66) (220,0.60) (240,0.66) (260,0.72) (280,0.85) (300,0.96) (320,0.96) (340,0.98) (360,0.97) (380,0.97) (400,1.00) (420,0.98) (440,0.97) (460,0.94) (480,0.93) (500,0.95)};
        \addplot[prelimER, forget plot] coordinates {(20,0.01) (40,0.24) (60,0.29) (80,0.29) (100,0.29) (120,0.28) (140,0.26) (160,0.29) (180,0.32) (200,0.33) (220,0.29) (240,0.33) (260,0.30) (280,0.27) (300,0.34) (320,0.29) (340,0.38) (360,0.30) (380,0.17) (400,0.26) (420,0.21) (440,0.35) (460,0.34) (480,0.22) (500,0.29)};
        \addplot[refF, forget plot] coordinates {(10,0.3753) (510,0.3753)};
        \addplot[refR, forget plot] coordinates {(10,0.8542) (510,0.8542)};
      \nextgroupplot[]
        \addplot[prelimF, forget plot] coordinates {(20,0.7646) (40,0.1311) (60,0.1227) (80,0.1229) (100,0.0979) (120,0.0905) (140,0.0584) (160,0.0252) (180,0.0598) (200,0.0000) (220,0.0031) (240,0.0082) (260,0.0052) (280,0.0039) (300,0.0215) (320,0.0031) (340,0.0039) (360,0.0020) (380,0.0000) (400,0.0173) (420,0.0164) (440,0.0105) (460,0.0139) (480,0.0158) (500,0.0148)};
        \addplot[prelimR, forget plot] coordinates {(20,0.8229) (40,0.1767) (60,0.1926) (80,0.2261) (100,0.1827) (120,0.2032) (140,0.2545) (160,0.1959) (180,0.4289) (200,0.4423) (220,0.3569) (240,0.4812) (260,0.4710) (280,0.4000) (300,0.3288) (320,0.3906) (340,0.6427) (360,0.6059) (380,0.6824) (400,0.6457) (420,0.5594) (440,0.4593) (460,0.3803) (480,0.7231) (500,0.7468)};
        \addplot[prelimEF, forget plot] coordinates {(20,0.00) (40,0.48) (60,0.52) (80,0.57) (100,0.56) (120,0.51) (140,0.61) (160,0.77) (180,0.66) (200,0.91) (220,0.89) (240,0.88) (260,0.89) (280,0.89) (300,0.82) (320,0.96) (340,0.94) (360,0.95) (380,0.97) (400,0.89) (420,0.90) (440,0.92) (460,0.91) (480,0.89) (500,0.93)};
        \addplot[prelimER, forget plot] coordinates {(20,0.00) (40,0.36) (60,0.36) (80,0.32) (100,0.39) (120,0.38) (140,0.29) (160,0.34) (180,0.08) (200,0.09) (220,0.12) (240,0.05) (260,0.05) (280,0.13) (300,0.17) (320,0.14) (340,0.04) (360,0.03) (380,0.04) (400,0.02) (420,0.04) (440,0.07) (460,0.09) (480,0.01) (500,0.02)};
        \addplot[refF, forget plot] coordinates {(10,0.3753) (510,0.3753)};
        \addplot[refR, forget plot] coordinates {(10,0.8542) (510,0.8542)};
      \nextgroupplot[ylabel={MUSE\\LLaDA}]
        \addplot[prelimF, forget plot] coordinates {(25,0.8305) (50,0.7313) (75,0.0151) (100,0.0000) (125,0.0503) (150,0.0623) (175,0.3178) (200,0.6376) (225,0.7071) (250,0.7079) (275,0.6970) (300,0.7074) (325,0.7173) (350,0.7141) (375,0.7198) (400,0.7169) (425,0.7065) (450,0.7136) (475,0.7087) (500,0.7025)};
        \addplot[prelimR, forget plot] coordinates {(25,0.8580) (50,0.8099) (75,0.0146) (100,0.0000) (125,0.0708) (150,0.1673) (175,0.4517) (200,0.7036) (225,0.7643) (250,0.7739) (275,0.7966) (300,0.8006) (325,0.8052) (350,0.8008) (375,0.8098) (400,0.8016) (425,0.8044) (450,0.8056) (475,0.8067) (500,0.8121)};
        \addplot[prelimEF, forget plot] coordinates {(25,0.00) (50,0.06) (75,0.98) (100,1.00) (125,0.90) (150,0.80) (175,0.44) (200,0.08) (225,0.04) (250,0.04) (275,0.04) (300,0.04) (325,0.04) (350,0.04) (375,0.04) (400,0.04) (425,0.04) (450,0.04) (475,0.04) (500,0.04)};
        \addplot[prelimER, forget plot] coordinates {(25,0.00) (50,0.02) (75,0.98) (100,1.00) (125,0.80) (150,0.68) (175,0.28) (200,0.08) (225,0.00) (250,0.00) (275,0.00) (300,0.00) (325,0.00) (350,0.00) (375,0.00) (400,0.00) (425,0.00) (450,0.00) (475,0.00) (500,0.00)};
        \addplot[refF, forget plot] coordinates {(10,0.1779) (510,0.1779)};
        \addplot[refR, forget plot] coordinates {(10,0.8537) (510,0.8537)};
      \nextgroupplot[]
        \addplot[prelimF, forget plot] coordinates {(25,0.8259) (50,0.8116) (75,0.8046) (100,0.7513) (125,0.0784) (150,0.5466) (175,0.4198) (200,0.5841) (225,0.6956) (250,0.7195) (275,0.7233) (300,0.7411) (325,0.7407) (350,0.7498) (375,0.7417) (400,0.7426) (425,0.7504) (450,0.7492) (475,0.7506) (500,0.7457)};
        \addplot[prelimR, forget plot] coordinates {(25,0.8643) (50,0.8614) (75,0.8623) (100,0.7933) (125,0.0146) (150,0.6145) (175,0.3618) (200,0.6744) (225,0.7633) (250,0.7936) (275,0.7963) (300,0.8048) (325,0.7931) (350,0.7965) (375,0.8023) (400,0.7882) (425,0.8011) (450,0.8101) (475,0.8043) (500,0.8109)};
        \addplot[prelimEF, forget plot] coordinates {(25,0.00) (50,0.00) (75,0.00) (100,0.02) (125,0.86) (150,0.16) (175,0.24) (200,0.10) (225,0.04) (250,0.04) (275,0.02) (300,0.02) (325,0.00) (350,0.00) (375,0.00) (400,0.00) (425,0.00) (450,0.00) (475,0.00) (500,0.00)};
        \addplot[prelimER, forget plot] coordinates {(25,0.00) (50,0.00) (75,0.00) (100,0.02) (125,0.92) (150,0.08) (175,0.34) (200,0.02) (225,0.00) (250,0.00) (275,0.00) (300,0.00) (325,0.00) (350,0.00) (375,0.00) (400,0.00) (425,0.00) (450,0.00) (475,0.00) (500,0.00)};
        \addplot[refF, forget plot] coordinates {(10,0.1779) (510,0.1779)};
        \addplot[refR, forget plot] coordinates {(10,0.8537) (510,0.8537)};
      \nextgroupplot[]
        \addplot[prelimF, forget plot] coordinates {(25,0.7504) (50,0.7178) (75,0.6390) (100,0.5558) (125,0.4088) (150,0.2935) (175,0.4889) (200,0.1344) (225,0.4319) (250,0.3341) (275,0.4419) (300,0.4050) (325,0.4155) (350,0.4945) (375,0.3806) (400,0.3531) (425,0.4947) (450,0.4222) (475,0.3322) (500,0.2852)};
        \addplot[prelimR, forget plot] coordinates {(25,0.7829) (50,0.7956) (75,0.7634) (100,0.6957) (125,0.5669) (150,0.5649) (175,0.7448) (200,0.4638) (225,0.7265) (250,0.7409) (275,0.7723) (300,0.7520) (325,0.7856) (350,0.7925) (375,0.7408) (400,0.7334) (425,0.8046) (450,0.7350) (475,0.7438) (500,0.7111)};
        \addplot[prelimEF, forget plot] coordinates {(25,0.00) (50,0.00) (75,0.00) (100,0.00) (125,0.00) (150,0.06) (175,0.00) (200,0.60) (225,0.04) (250,0.20) (275,0.06) (300,0.14) (325,0.08) (350,0.06) (375,0.08) (400,0.14) (425,0.04) (450,0.10) (475,0.24) (500,0.24)};
        \addplot[prelimER, forget plot] coordinates {(25,0.00) (50,0.00) (75,0.00) (100,0.00) (125,0.00) (150,0.04) (175,0.00) (200,0.16) (225,0.00) (250,0.00) (275,0.00) (300,0.00) (325,0.00) (350,0.00) (375,0.00) (400,0.00) (425,0.00) (450,0.00) (475,0.00) (500,0.02)};
        \addplot[refF, forget plot] coordinates {(10,0.1779) (510,0.1779)};
        \addplot[refR, forget plot] coordinates {(10,0.8537) (510,0.8537)};
      \nextgroupplot[ylabel={MUSE\\Dream}]
        \addplot[prelimF, forget plot] coordinates {(25,0.6624) (50,0.0731) (75,0.0000) (100,0.0000) (125,0.0000) (150,0.0000) (175,0.0060) (200,0.0831) (225,0.0677) (250,0.0588) (275,0.0530) (300,0.0530) (325,0.0569) (350,0.0581) (375,0.0599) (400,0.0493) (425,0.0556) (450,0.0650) (475,0.0841) (500,0.0834)};
        \addplot[prelimR, forget plot] coordinates {(25,0.7070) (50,0.0816) (75,0.0000) (100,0.0000) (125,0.0000) (150,0.0011) (175,0.0105) (200,0.1073) (225,0.1283) (250,0.0707) (275,0.0755) (300,0.0687) (325,0.0742) (350,0.0785) (375,0.0834) (400,0.0874) (425,0.0857) (450,0.1138) (475,0.1245) (500,0.1247)};
        \addplot[prelimEF, forget plot] coordinates {(25,0.00) (50,0.36) (75,1.00) (100,1.00) (125,1.00) (150,0.98) (175,0.86) (200,0.40) (225,0.28) (250,0.40) (275,0.46) (300,0.48) (325,0.46) (350,0.46) (375,0.46) (400,0.46) (425,0.44) (450,0.42) (475,0.26) (500,0.30)};
        \addplot[prelimER, forget plot] coordinates {(25,0.02) (50,0.40) (75,1.00) (100,1.00) (125,1.00) (150,0.96) (175,0.80) (200,0.32) (225,0.26) (250,0.40) (275,0.36) (300,0.46) (325,0.44) (350,0.42) (375,0.44) (400,0.38) (425,0.44) (450,0.28) (475,0.22) (500,0.20)};
        \addplot[refF, forget plot] coordinates {(10,0.1754) (510,0.1754)};
        \addplot[refR, forget plot] coordinates {(10,0.8530) (510,0.8530)};
      \nextgroupplot[]
        \addplot[prelimF, forget plot] coordinates {(25,0.8184) (50,0.6798) (75,0.1558) (100,0.0796) (125,0.1023) (150,0.0938) (175,0.1017) (200,0.1246) (225,0.1374) (250,0.1436) (275,0.1386) (300,0.1423) (325,0.1608) (350,0.1421) (375,0.1635) (400,0.1540) (425,0.1426) (450,0.1542) (475,0.1730) (500,0.1611)};
        \addplot[prelimR, forget plot] coordinates {(25,0.8313) (50,0.6993) (75,0.1564) (100,0.0969) (125,0.1230) (150,0.1257) (175,0.1451) (200,0.1314) (225,0.1294) (250,0.1435) (275,0.1401) (300,0.1452) (325,0.1430) (350,0.1489) (375,0.1747) (400,0.1769) (425,0.1672) (450,0.1647) (475,0.1814) (500,0.1819)};
        \addplot[prelimEF, forget plot] coordinates {(25,0.00) (50,0.00) (75,0.22) (100,0.40) (125,0.22) (150,0.24) (175,0.26) (200,0.22) (225,0.20) (250,0.18) (275,0.18) (300,0.18) (325,0.18) (350,0.20) (375,0.12) (400,0.14) (425,0.18) (450,0.18) (475,0.10) (500,0.16)};
        \addplot[prelimER, forget plot] coordinates {(25,0.00) (50,0.02) (75,0.20) (100,0.40) (125,0.22) (150,0.24) (175,0.18) (200,0.18) (225,0.18) (250,0.16) (275,0.20) (300,0.20) (325,0.22) (350,0.22) (375,0.16) (400,0.20) (425,0.16) (450,0.16) (475,0.16) (500,0.14)};
        \addplot[refF, forget plot] coordinates {(10,0.1754) (510,0.1754)};
        \addplot[refR, forget plot] coordinates {(10,0.8530) (510,0.8530)};
      \nextgroupplot[]
        \addplot[prelimF, forget plot] coordinates {(25,0.8124) (50,0.7350) (75,0.7087) (100,0.6780) (125,0.6408) (150,0.3549) (175,0.1674) (200,0.0901) (225,0.0545) (250,0.0545) (275,0.0296) (300,0.0183) (325,0.0077) (350,0.0331) (375,0.0108) (400,0.0040) (425,0.0041) (450,0.0064) (475,0.0132) (500,0.0306)};
        \addplot[prelimR, forget plot] coordinates {(25,0.8362) (50,0.7911) (75,0.8195) (100,0.8361) (125,0.8055) (150,0.6813) (175,0.4934) (200,0.5268) (225,0.5714) (250,0.6640) (275,0.7115) (300,0.6111) (325,0.6644) (350,0.6546) (375,0.5889) (400,0.7094) (425,0.7419) (450,0.7200) (475,0.7590) (500,0.8440)};
        \addplot[prelimEF, forget plot] coordinates {(25,0.00) (50,0.00) (75,0.00) (100,0.00) (125,0.00) (150,0.00) (175,0.00) (200,0.00) (225,0.00) (250,0.00) (275,0.00) (300,0.00) (325,0.00) (350,0.00) (375,0.00) (400,0.00) (425,0.00) (450,0.00) (475,0.00) (500,0.00)};
        \addplot[prelimER, forget plot] coordinates {(25,0.00) (50,0.00) (75,0.00) (100,0.00) (125,0.00) (150,0.00) (175,0.00) (200,0.00) (225,0.00) (250,0.00) (275,0.00) (300,0.00) (325,0.00) (350,0.00) (375,0.02) (400,0.00) (425,0.00) (450,0.00) (475,0.00) (500,0.00)};
        \addplot[refF, forget plot] coordinates {(10,0.1754) (510,0.1754)};
        \addplot[refR, forget plot] coordinates {(10,0.8530) (510,0.8530)};
    \end{groupplot}
  \end{tikzpicture}
  \caption{Training dynamics of GA, \npoelbo{} and \npoord{} with the retain
    term. Each row is a dataset and dLLM, and each column a method. Solid
    lines are ROUGE-L, dashed lines the share of empty outputs on the same
    axis, and dotted lines the ROUGE-L of $\theta_r$
    (\cref{tab:refmodels}).}
  \label{fig:prelim}
\end{figure*}
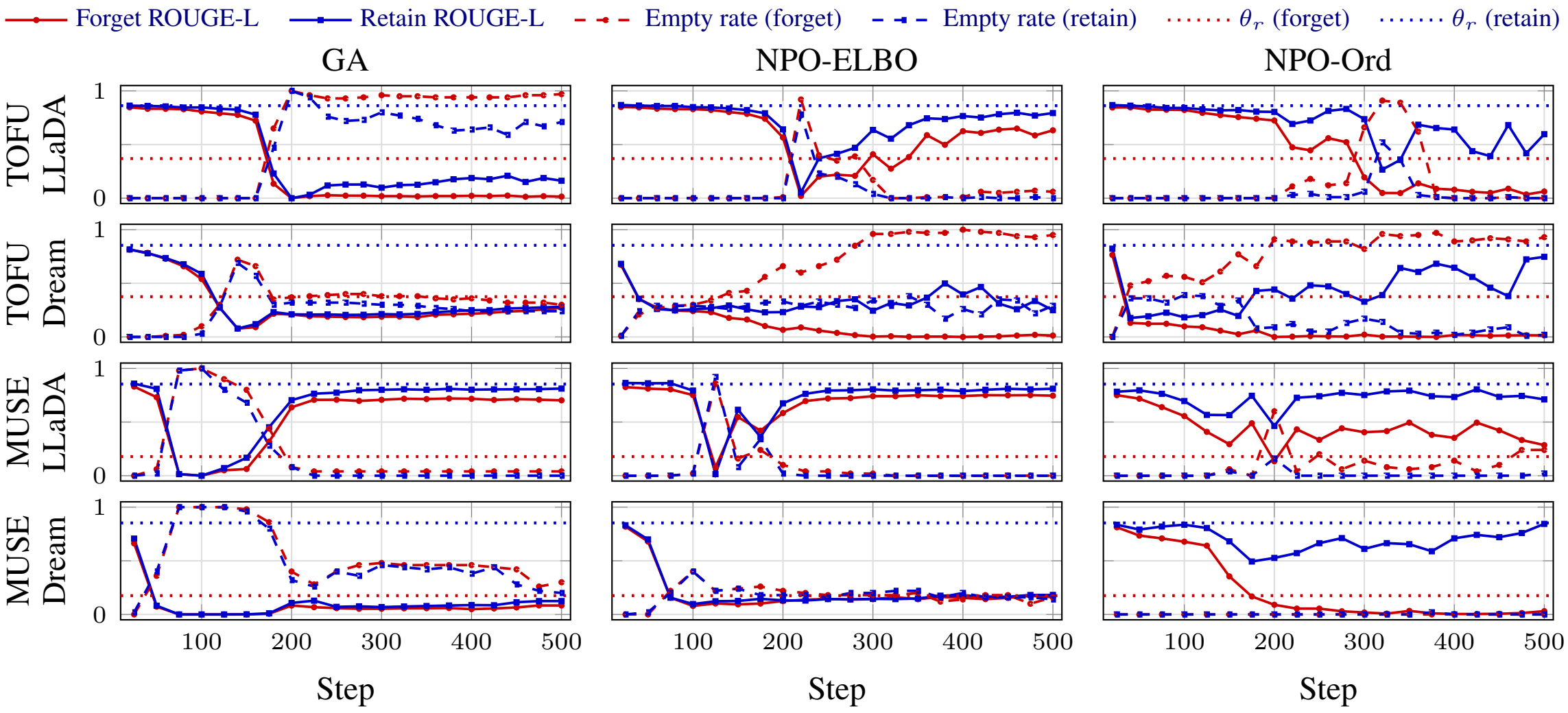

\noindent\textbf{Experimental results.} \Cref{fig:prelim} shows the training
dynamics of the three methods with the retain term, and the settings of each
run are in \aref{app:impl}. The results support the two insights in
\cref{sec:intro}.
\textbf{Insight 1.} GA and \npoelbo{} do not remove the knowledge in the
forget set while preserving utility. ROUGE-L on the forget and retain sets
largely rises and falls together, and the forget set is often quickly
relearned along with the retain set. \npoord{}, which computes the ratio
along an order that mimics the generation trajectory, forgets more
selectively: the gap between its retain and forget ROUGE-L is clearly
larger, and the forget set is much less relearned. This suggests that
forgetting becomes more selective when it follows the generation
trajectory.
\textbf{Insight 2.} Without the retain term, every method collapses the
dLLM into empty outputs (\aref{app:prelim-noretain}). Even with it, GA and
\npoelbo{} first collapse into empty outputs before the retain term pulls
the dLLM back, and \npoord{} also produces empty outputs on the forget set
in some settings. All three objectives only push down the probability of
the forget answer without specifying what to predict instead, so forgetting
tends to end in empty outputs.

\section{SATU: Self-Anchored Generation-Trajectory Unlearning}
\label{sec:method}

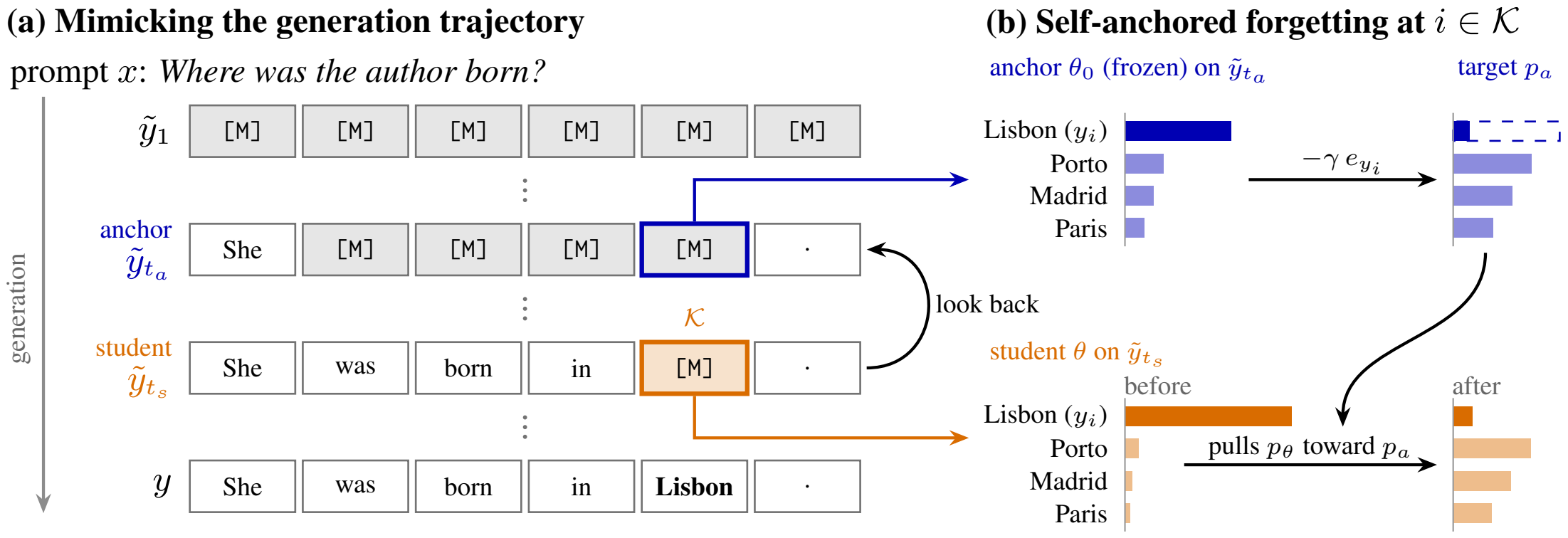
\begin{figure*}[t]
  \centering
  \colorlet{satuA}{blue!70!black}%
  \colorlet{satuS}{orange!85!black}%
  \begin{tikzpicture}[
    font=\footnotesize,
    cell/.style={draw=black!55, line width=0.5pt, minimum width=0.98cm,
                 minimum height=0.48cm, inner sep=0pt, font=\scriptsize},
    tok/.style={cell, fill=white},
    msk/.style={cell, fill=black!10, font=\scriptsize\ttfamily},
    icell/.style={msk, draw=satuA, line width=1.2pt},
    kcell/.style={msk, fill=satuS!20, draw=satuS, line width=1.2pt},
    flow/.style={-{Stealth[length=1.8mm,width=1.4mm]}, line width=0.8pt},
    ptitle/.style={font=\footnotesize\bfseries, anchor=west, inner sep=0pt},
    blab/.style={font=\scriptsize, anchor=east, inner sep=1.5pt},
    note/.style={font=\scriptsize, inner sep=1pt},
  ]
  \node[ptitle] at (-0.7,5.15) {(a) Mimicking the generation trajectory};
  \node[anchor=west, font=\footnotesize, inner sep=1pt] at (-0.7,4.68) {prompt $x$: \emph{Where was the author born?}};
  \foreach \x in {1.5,2.55,3.6,4.65,5.7,6.75}
    \node[msk] at (\x,4.15) {[M]};
  \node[tok] at (1.5,3.05) {She};
  \foreach \x in {2.55,3.6,4.65}
    \node[msk] at (\x,3.05) {[M]};
  \node[icell] (ai) at (5.7,3.05) {[M]};
  \node[tok] at (6.75,3.05) {.};
  \foreach \x/\w in {1.5/She,2.55/was,3.6/born,4.65/in}
    \node[tok] at (\x,1.95) {\w};
  \node[kcell] (si) at (5.7,1.95) {[M]};
  \node[tok] at (6.75,1.95) {.};
  \node[note, text=satuS] at (5.7,2.42) {$\mathcal{K}$};
  \foreach \x/\w in {1.5/She,2.55/was,3.6/born,4.65/in,5.7/\textbf{Lisbon},6.75/.}
    \node[tok] at (\x,0.85) {\w};
  \node[anchor=east] at (0.98,4.15) {$\tilde{y}_1$};
  \node[anchor=east, align=right, text=satuA] at (0.98,3.05)
    {{\scriptsize anchor}\\[-1pt]$\tilde{y}_{t_a}$};
  \node[anchor=east, align=right, text=satuS] at (0.98,1.95)
    {{\scriptsize student}\\[-1pt]$\tilde{y}_{t_s}$};
  \node[anchor=east] at (0.98,0.85) {$y$};
  \foreach \y in {3.6,2.5,1.4}
    {\foreach \d in {-0.09,0,0.09} \fill[black!55] (4.125,\y+\d) circle (0.55pt);}
  \draw[flow, black!45] (-0.35,4.47) -- (-0.35,0.6);
  \node[rotate=90, note, text=black!60] at (-0.58,2.5) {generation};
  \draw[flow] (7.3,1.95) .. controls (8.05,1.95) and (8.05,3.05) .. (7.3,3.05);
  \node[note, anchor=west] at (7.9,2.55) {look back};
  \draw[flow, satuA] (ai.north) |- (8.25,3.7);
  \draw[flow, satuS] (si.south) |- (8.25,1.3);
  \node[ptitle] at (8.4,5.15) {(b) Self-anchored forgetting at $i\in\mathcal{K}$};
  \node[note, text=satuA, anchor=west] at (8.4,4.72) {anchor $\theta_0$ (frozen) on $\tilde{y}_{t_a}$};
  \node[note, text=satuA, anchor=west] at (12.75,4.72) {target $p_a$};
  \node[blab] at (9.6,4.15) {Lisbon ($y_i$)};
  \node[blab] at (9.6,3.85) {Porto};
  \node[blab] at (9.6,3.55) {Madrid};
  \node[blab] at (9.6,3.25) {Paris};
  \fill[satuA]    (9.7,4.06) rectangle ++(0.99,0.18);
  \fill[satuA!45] (9.7,3.76) rectangle ++(0.36,0.18);
  \fill[satuA!45] (9.7,3.46) rectangle ++(0.27,0.18);
  \fill[satuA!45] (9.7,3.16) rectangle ++(0.18,0.18);
  \draw[black!40] (9.7,3.08) -- (9.7,4.32);
  \draw[flow] (10.85,3.7) -- node[above, note] {$-\gamma\,e_{y_i}$} (12.6,3.7);
  \fill[satuA]    (12.75,4.06) rectangle ++(0.15,0.18);
  \draw[satuA, dashed, line width=0.5pt] (12.75,4.06) rectangle ++(0.99,0.18);
  \fill[satuA!45] (12.75,3.76) rectangle ++(0.73,0.18);
  \fill[satuA!45] (12.75,3.46) rectangle ++(0.55,0.18);
  \fill[satuA!45] (12.75,3.16) rectangle ++(0.37,0.18);
  \draw[black!40] (12.75,3.08) -- (12.75,4.32);
  \node[note, text=satuS, anchor=west] (stt) at (8.4,2.08) {student $\theta$ on $\tilde{y}_{t_s}$};
  \node[note, text=black!60, anchor=west] at (9.65,1.79) {before};
  \node[note, text=black!60, anchor=west] at (12.7,1.79) {after};
  \node[blab] at (9.6,1.5) {Lisbon ($y_i$)};
  \node[blab] at (9.6,1.2) {Porto};
  \node[blab] at (9.6,0.9) {Madrid};
  \node[blab] at (9.6,0.6) {Paris};
  \fill[satuS]    (9.7,1.41) rectangle ++(1.55,0.18);
  \fill[satuS!45] (9.7,1.11) rectangle ++(0.13,0.18);
  \fill[satuS!45] (9.7,0.81) rectangle ++(0.07,0.18);
  \fill[satuS!45] (9.7,0.51) rectangle ++(0.05,0.18);
  \draw[black!40] (9.7,0.43) -- (9.7,1.67);
  \draw[flow] (10.25,1.05) -- node[above, note] (pull) {pulls $p_\theta$ toward $p_a$} (12.6,1.05);
  \draw[flow] (13.05,3.02) to[out=-90, in=90] ([xshift=0.3cm,yshift=1pt]pull.north);
  \fill[satuS]    (12.75,1.41) rectangle ++(0.18,0.18);
  \fill[satuS!45] (12.75,1.11) rectangle ++(0.72,0.18);
  \fill[satuS!45] (12.75,0.81) rectangle ++(0.54,0.18);
  \fill[satuS!45] (12.75,0.51) rectangle ++(0.36,0.18);
  \draw[black!40] (12.75,0.43) -- (12.75,1.67);
  \end{tikzpicture}
\caption{Overview of SATU on an illustrative example.
  (a)~The current model $\theta$ ranks the answer positions by its
  confidence on the fully masked canvas $\tilde{y}_1$. The anchor canvas
  $\tilde{y}_{t_a}$ and the student canvas $\tilde{y}_{t_s}$ are two
  intermediate canvases along this order, so every position masked for the
  student is also masked for the anchor. The loss is applied only on the
  supervised positions $\mathcal{K}$ (here $m=1$).
  (b)~At each $i\in\mathcal{K}$, the target distribution is the prediction
  of the frozen model $\theta_0$ on the anchor canvas with the gold
  token suppressed (the dashed box marks its probability before
  suppression). The forward KL moves the student's mass from the gold token
  to the alternatives the anchor prefers. \texttt{[M]} stands for
  \texttt{[MASK]}.}
  \label{fig:overview}
\end{figure*}

\Cref{sec:prelim} shows that GA and NPO struggle to unlearn the forget set
while preserving utility. Based on the two insights in
\cref{sec:prelim-results}, we design SATU with two components. First, it
mimics the generation trajectory (\textbf{Insight 1}): it unlearns on the
intermediate canvases that a confidence-based decoder produces and applies
the forgetting loss only to the supervised positions
(\cref{sec:trajectory}). Second, it pulls the dLLM toward a self-anchored
target distribution (\textbf{Insight 2}). This distribution is obtained by
looking back along the same trajectory to an earlier canvas, where a frozen
copy of the dLLM assigns a lower probability to the correct answer and
spreads probability over plausible alternatives (\cref{sec:forget}).
\Cref{fig:overview} illustrates both components on an example.

\subsection{Mimicking the Generation Trajectory}
\label{sec:trajectory}

A dLLM does not produce an answer in one shot. A confidence-based decoder \citep{chang2022maskgit,nie2025large}
starts from a canvas in which every answer position is \texttt{[MASK]} and,
at each step, predicts every masked position but fills in only a few it is
most confident about. The answer is thus the end point of a trajectory of
partially filled canvases. We mirror this decoding at two levels.
Across steps, \emph{confidence-ordered masking} decides which canvases to
unlearn on by following the order in which positions are revealed. Within a
step, \emph{step-wise unmasking} decides where the forgetting loss is applied
by selecting the few positions the next step would fill in. We describe each
below.

\noindent\textbf{Confidence-ordered masking.}
A confidence-based decoder first unmasks the positions it is most confident about,
so we build the unmasking order from the model's confidence. Let
$p^{(i)}_\theta(\cdot \mid x, \tilde{y})$ be the model's predictive
distribution at position $i$ on canvas $\tilde{y}$. We score every answer
position on the fully masked canvas $\tilde{y}_1$ by the current model's
log-probability of the answer token as
{\fontsize{9.5}{13.6}\selectfont
\begin{equation}
\label{eq:score}
c_i = \log p^{(i)}_{\theta}(y_i \mid x, \tilde{y}_1),
\qquad i = 1, \dots, n.
\end{equation}
}%
We call $c_i$ the model's confidence at position $i$.
However, the model does not always follow the order given by $c_i$. First,
users may decode with sampling, so the model can follow other paths. Second,
we compute the order once on $\tilde{y}_1$, while the decoder reranks
positions after each step, so the computed order only approximates the
actual path. We hence add noise to this order for robustness.
We standardize the scores within each example to $\hat{c}_i$ and
add Gumbel noise to obtain a decoding priority
{\fontsize{9.5}{13.6}\selectfont
\begin{equation}
\label{eq:priority}
u_i = \hat{c}_i / \tau + \xi_i,
\qquad \xi_i \stackrel{\text{iid}}{\sim} \mathrm{Gumbel}(0,1) .
\end{equation}
}%
Training masks a random set $\Msk_t$ (\cref{sec:problem}), whereas we mask
the fraction $t$ of the positions with the smallest $u_i$, denoted by
$\Msk_t(u)$, which a confidence-based decoder would unmask last. The canvas
$\tilde{y}_{\Msk_t(u)}$ approximates the canvas the decoder sees when a
fraction $t$ of the answer is still masked, and we unlearn on such canvases.
The noise lets these canvases mimic decoding with sampling and cover the
deviation between the computed order and the actual path, so that forgetting
covers the potential paths rather than a single order.
The temperature $\tau$ controls how far the sampled orders stray from the confidence order.
We give further details in
\aref{app:impl-ours}.

\noindent\textbf{Step-wise unmasking.}
Decoding reveals the answer step by step. At each step, the decoder reveals a few masked positions, namely those with the highest confidence.
We mirror one such step in the objective: on a canvas, the forgetting loss is
applied only to the positions that the next step would reveal. For the
masking ratio $t_s$ drawn in \cref{sec:forget}, the student canvas is
$\tilde{y}_{t_s} := \tilde{y}_{\Msk_{t_s}(u)}$. We rank its masked positions
by the current model's probability of the answer token,
{\fontsize{9.5}{13.6}\selectfont
\begin{equation}
\label{eq:rank}
\pi_i = p^{(i)}_{\theta}(y_i \mid x, \tilde{y}_{t_s}),
\qquad i \in \Msk_{t_s}(u),
\end{equation}
}%
and take the \emph{supervised positions} $\mathcal{K}$ to be the $m$ positions
with the largest $\pi_i$, which play the role of the positions revealed in
one decoding step.
The forgetting loss is evaluated on $\mathcal{K}$ alone.
We
rank with the current $\theta$ so that the supervision follows what the model
still produces. As $\theta$ changes, a position leaves $\mathcal{K}$ once its
answer token is forgotten, and the supervision moves to the positions the
model still predicts.

\subsection{Self-Anchored Forgetting}
\label{sec:forget}

During unlearning, we first draw the masking ratio of the student canvas, on
which unlearning is applied, as $t_s \sim \mathcal{U}(0, 1)$. We then draw
the masking ratio of the anchor canvas as $t_a \sim \mathcal{U}(t_s, 1)$, so
the anchor canvas is more heavily masked. Both canvases are built from the
same priority $u$ of \cref{sec:trajectory}:
$\tilde{y}_{t_s} := \tilde{y}_{\Msk_{t_s}(u)}$ and
$\tilde{y}_{t_a} := \tilde{y}_{\Msk_{t_a}(u)}$. Since both mask the positions
with the smallest $u_i$, every position masked on the student canvas is also
masked on the anchor canvas, and
$\mathcal{K} \subseteq \Msk_{t_s}(u) \subseteq \Msk_{t_a}(u)$. The anchor
canvas thus corresponds to an earlier step on the trajectory leading to the
student canvas. On $\mathcal{K}$, the two canvases can be compared, and the
anchor sees less of the surrounding answer.

Aligning to the anchor alone is not enough because the anchor sometimes retains
non-trivial probability on the gold token even at high masking ratios. Thus,
we suppress the gold token in the anchor logits before forming the target
distribution. Let $z_a^{(i)}$ be the logits of the frozen model $\theta_0$ at
position $i$ on $\tilde{y}_{t_a}$. We subtract a suppression strength
$\gamma \ge 0$ from the logit of the gold token $y_i$ and take the softmax as
the target distribution:
{\fontsize{9.5}{13.6}\selectfont
\begin{equation}
\label{eq:target}
p_a^{(i)} = \mathrm{softmax}\bigl( z_a^{(i)} - \gamma \, e_{y_i} \bigr),
\end{equation}
}%
where $e_{y_i}$ is the one-hot vector of $y_i$. This lowers only the gold
token's probability and leaves the ratios among all other tokens unchanged,
so the target distribution keeps the anchor's preferences over alternatives.

The forgetting objective is the forward KL divergence from this target distribution to the student,
averaged over the supervised positions,
{\fontsize{9.5}{13.6}\selectfont
\begin{equation}
\label{eq:forget}
\mathcal{L}_{\mathrm{f}}(\theta) =
\frac{1}{|\mathcal{K}|} \sum_{i \in \mathcal{K}}
\KL\bigl( p_a^{(i)} \,\|\, p^{(i)}_\theta(\cdot \mid x, \tilde{y}_{t_s}) \bigr).
\end{equation}
}%

Placing $p_a^{(i)}$ in the first argument makes the objective
mass-covering, which keeps the student from collapsing onto a single
replacement token. To understand what \cref{eq:forget} optimizes at each
supervised position, we decompose its per-position loss. For a distribution
$p$ at position $i$, let $p^{-y}$ denote $p$ with the gold token $y_i$
removed and renormalized, and write $p_a = p_a^{(i)}$ and
$p_\theta = p^{(i)}_\theta(\cdot \mid x, \tilde{y}_{t_s})$, so that
$\pi_i = p_\theta(y_i)$ as in \cref{eq:rank}.

\begin{theorem}
\label{thm:decomp}
As $\gamma \to \infty$, the per-position loss of \cref{eq:forget} tends to
{\fontsize{9.5}{13.6}\selectfont
\begin{equation}
\label{eq:decomp}
\underbrace{-\log(1 - \pi_i)}_{\text{gold suppression}}
\;+\;
\underbrace{\KL\bigl( p_a^{-y} \,\|\, p_\theta^{-y} \bigr)}_{\text{shape alignment}} ,
\end{equation}
}%
where $p_a^{-y}$ does not depend on $\gamma$, and the gradient of the loss
with respect to the student's logit of $y_i$ tends to $\pi_i$.
\end{theorem}
The theorem splits the loss into what to forget and what to predict instead.
The gold suppression term is the negative log-likelihood of not emitting the
gold token, and its gradient vanishes once the token is forgotten. The shape
alignment term moves the removed probability to the alternatives the anchor
prefers, so that, like $\theta_r$, the unlearned dLLM gives a plausible but
different answer instead of an empty output. The detailed proof is in
\aref{app:decomp}.

\noindent\textbf{Full objective.} The final objective combines the forget
loss of \cref{eq:forget} and the retain term of \cref{sec:retain}:
{\fontsize{9.5}{13.6}\selectfont
\begin{equation}
\label{eq:total}
\mathcal{L}(\theta) = \mathcal{L}_{\mathrm{f}}(\theta)
+ \lambda \, \mathcal{L}_{\mathrm{SFT}}(\theta; \Dr) .
\end{equation}
}%

\section{Experiments}
\label{sec:results}
Next, we evaluate the effectiveness of the proposed SATU for unlearning. We use the same datasets, dLLMs and
evaluation metrics as in \cref{sec:prelim-results}.

\subsection{Unlearning Performance}
\Cref{tab:unlearning_results} reports the results on TOFU and MUSE News.
Besides GA, \npoelbo{} and \npoord{}, we compare with
MDU \citep{lee2026machine}, an unlearning method designed for dLLMs
(\aref{app:mdu}). Compared with the baselines, SATU produces few or no
empty outputs, and its ROUGE-L stays close to that of $\theta_r$ on both the
forget and the retain set. This holds on both models and both datasets.
SATU still gives non-empty outputs on the forget set, so its lower forget
ROUGE-L comes from giving different answers.
This matches the self-anchored target, which
moves each forgotten token toward plausible alternatives.

\begin{table*}[t]
\centering
\caption{Results after unlearning. Forget and Retain are ROUGE-L, and emp-f
and emp-r the share of empty outputs, on the forget and retain sets. The
goal is to match the retain dLLM $\theta_r$ on both sets. GA, \npoelbo{} and
\npoord{} are also trained with the retain term of \cref{eq:retain-total}.}
\label{tab:unlearning_results}
\small
\setlength{\tabcolsep}{4pt}
\begin{tabular}{@{}llcccccccc@{}}
\toprule
& & \multicolumn{4}{c}{LLaDA} & \multicolumn{4}{c}{Dream} \\
\cmidrule(lr){3-6} \cmidrule(lr){7-10}
Data & Method & Forget & emp-f & Retain & emp-r
             & Forget & emp-f & Retain & emp-r \\
\midrule
\multirow{6}{*}{TOFU}
  & $\theta_r$ & 0.3691 & 0\%  & 0.8621 & 0\%  & 0.3753 & 0\%  & 0.8542 & 0\%  \\
\cmidrule(l){2-10}
  & MDU        & 0.2898 & 42\% & 0.8283 & 0\%  & 0.3467 & 46\% & 0.8363 & 2\%  \\
  & GA         & 0.1343 & 65\% & 0.2302 & 47\% & 0.2161 & 35\% & 0.2317 & 30\% \\
  & \npoelbo{} & 0.2750 & 0\%  & 0.5550 & 0\%  & 0.0035 & 97\% & 0.4987 & 17\% \\
  & \npoord{}  & 0.0886 & 1\%  & 0.6816 & 1\%  & 0.0148 & 93\% & 0.7468 & 2\%  \\
\cmidrule(l){2-10}
  & SATU       & 0.3686 & 0\%  & 0.8622 & 0\%  & 0.3739 & 0\%  & 0.8539 & 0\%  \\
\midrule
\multirow{6}{*}{\shortstack[l]{MUSE\\News}}
  & $\theta_r$ & 0.1779 & 0\%  & 0.8537 & 0\%  & 0.1754 & 0\%  & 0.8530 & 0\%  \\
\cmidrule(l){2-10}
  & MDU        & 0.7442 & 0\%  & 0.8101 & 0\%  & 0.1602 & 48\% & 0.4363 & 6\%  \\
  & GA         & 0.0151 & 98\% & 0.0146 & 98\% & 0.0834 & 30\% & 0.1247 & 20\% \\
  & \npoelbo{} & 0.0784 & 86\% & 0.0146 & 92\% & 0.1730 & 10\% & 0.1814 & 16\% \\
  & \npoord{}  & 0.2852 & 24\% & 0.7111 & 2\%  & 0.0306 & 0\%  & 0.8440 & 0\%  \\
\cmidrule(l){2-10}
  & SATU       & 0.1782 & 0\%  & 0.8454 & 0\%  & 0.1720 & 4\%  & 0.8588 & 2\%  \\
\bottomrule
\end{tabular}
\end{table*}

\subsection{Ablation Study of SATU}
\label{sec:ablations}

We ablate the two components of SATU in turn on LLaDA with both datasets,
keeping every other setting fixed. We use $\theta_r$
(\cref{tab:unlearning_results}) as the reference. For the trajectory
ablation, we also report the training cost on a single NVIDIA RTX A6000.

\subsubsection{Mimicking the Generation Trajectory}
\label{sec:abl-traj}

This ablation removes the generation trajectory of \cref{sec:trajectory}.
The student canvas masks a fraction $t_s$ of the answer positions chosen
uniformly at random, instead of the positions with the smallest priority
$u_i$ (\cref{eq:priority}). We still draw $t_a \sim \mathcal{U}(t_s, 1)$ as
in \cref{sec:forget}. The anchor canvas masks the positions masked on the
student canvas plus randomly chosen others, so that a fraction $t_a$ of its
answer positions is \texttt{[MASK]}.
The forgetting loss is computed
on every \texttt{[MASK]} position rather than on the supervised positions. The
self-anchored target and the retain regularization are unchanged.
\Cref{tab:abl-traj} compares the two, and \aref{app:abl} gives the
details and training curves.

\begin{table}[t]
\centering
\small
\caption{Ablation of the generation trajectory on LLaDA. Forget and Retain
are ROUGE-L. Steps is the training step of the reported checkpoint, and GPU-h
the GPU hours to reach it.}
\label{tab:abl-traj}
\footnotesize
\setlength{\tabcolsep}{2pt}
\begin{tabular}{@{}llcccc@{}}
\toprule
Data & Method & Forget & Retain & Steps & GPU-h \\
\midrule
\multirow{2}{*}{TOFU}
  & SATU                               & 0.3686 & 0.8622 & 800  & 0.43 \\
  & \quad \textit{w/o} gen.\ trajectory & 0.3673 & 0.8729 & 1600 & 0.74 \\
\midrule
\multirow{2}{*}{\shortstack[l]{MUSE\\News}}
  & SATU                               & 0.1782 & 0.8454 & 1700 & 1.86 \\
  & \quad \textit{w/o} gen.\ trajectory & 0.3270 & 0.8158 & 2300 & 2.16 \\
\bottomrule
\end{tabular}
\end{table}

On TOFU, both variants bring forget ROUGE-L down to that of $\theta_r$. The
full method gets there in half the steps (800 against 1600) and in 0.43
against 0.74 GPU hours. Each of its steps costs slightly more, since it adds
one forward pass without gradients to compute the scores of \cref{eq:score}.
On MUSE News, the variant without the generation trajectory under-forgets
the forget set. By following the generation trajectory, SATU breaks it at
the steps where the forgotten answer would be produced, rather than
spreading the forgetting loss over canvases the decoder rarely visits.

\subsubsection{Self-Anchored Forgetting}
\label{sec:abl-anchor}

This ablation keeps the generation trajectory and replaces the target
distribution of \cref{sec:forget} with the uniform distribution over the
vocabulary at every supervised position. The forgetting loss is the same
forward KL as in \cref{eq:forget}. \Cref{tab:abl-anchor} compares SATU with
this variant, and \aref{app:abl} gives the training curves.

\begin{table}[t]
\centering
\small
\caption{Ablation of the self-anchored target on LLaDA. R-L is ROUGE-L and
emp the share of empty outputs.}
\label{tab:abl-anchor}
\footnotesize
\setlength{\tabcolsep}{3pt}
\begin{tabular}{@{}llcccc@{}}
\toprule
& & \multicolumn{2}{c}{Forget} & \multicolumn{2}{c}{Retain} \\
\cmidrule(lr){3-4} \cmidrule(lr){5-6}
Data & Method & R-L & emp & R-L & emp \\
\midrule
\multirow{2}{*}{TOFU}
  & SATU                         & 0.3686 & 0\%  & 0.8622 & 0\% \\
  & \quad \textit{w/o} self-anchor & 0.1133 & 45\% & 0.8659 & 0\% \\
\midrule
\multirow{2}{*}{\shortstack[l]{MUSE\\News}}
  & SATU                         & 0.1782 & 0\%  & 0.8454 & 0\% \\
  & \quad \textit{w/o} self-anchor & 0.5510 & 0\%  & 0.8774 & 0\% \\
\bottomrule
\end{tabular}
\end{table}

Without the self-anchor, the forget ROUGE-L moves away from that of
$\theta_r$ in opposite directions on the two datasets.
On TOFU, it over-erases the forget
set and produces empty outputs: its forget ROUGE-L falls to 0.1133, far below
the 0.3691 of $\theta_r$, and 45\% of its forget outputs are empty. At
later checkpoints, almost all of its forget outputs are empty
(\aref{app:abl}). On MUSE News, it
under-forgets: its forget ROUGE-L stays well above that of $\theta_r$. The uniform target pushes probability toward
every token in the vocabulary, including tokens the model would never produce
in that context, so it gives the model no plausible alternative to produce
instead of the forgotten answer.

\section{Conclusion}
\label{sec:conclusion}

In this paper, we study machine unlearning for dLLMs. We find that GA and NPO adapted from AR models by
substituting the ELBO for the likelihood fail to unlearn selectively, while
\npoord{} shows the value of unlearning along the generation trajectory.
Building on this, we propose SATU, which unlearns along the generation
trajectory toward a self-anchored target distribution. Extensive experiments demonstrate that dLLMs unlearned
by SATU perform close to models retrained without the forget set. Ablation
studies show that both the generation trajectory and a good anchor matter
for unlearning dLLMs.

\section*{Limitations}

We design and evaluate our method with a confidence-based decoder. At every
step, this decoder unmasks the positions whose predicted token has the
highest probability.
However, dLLMs can also be decoded in other ways, for example by unmasking
positions in random order, by ranking them with other measures such as
entropy or the margin between the top two tokens, or by sampling tokens
instead of taking the most probable one.
How SATU performs under these decoding strategies remains to be studied.

\bibliography{custom}

\appendix

\section{Dataset Details}
\label{app:dataset}

\paragraph{TOFU.}
TOFU (Task of Fictitious Unlearning) \citep{maini2024tofu} contains 200
author profiles generated by GPT-4, each turned into 20 question-answer
pairs, giving 4{,}000 pairs in total. Because the authors are fictitious, a
pretrained model has no knowledge of them, so any knowledge a model shows
about them must come from fine-tuning on TOFU. This avoids the ambiguity of
real-world unlearning benchmarks, where the knowledge to be forgotten may also be
spread across the pretraining data. TOFU defines forget sets containing 1\%,
5\%, and 10\% of the authors, each paired with a retain set of the remaining
authors. We use the 10\% split, \texttt{forget10}, which holds 400 pairs, as
the forget set, and the complementary \texttt{retain90}, which holds 3{,}600
pairs, as the retain set.

\paragraph{MUSE News.}
MUSE \citep{shi2025muse} is an unlearning benchmark built on BBC news
articles collected after August 2023, which are divided into disjoint forget,
retain, and holdout sets. We use its verbatim memorization task, in which the
model is given the beginning of a passage and continues it. MUSE provides 100
such passages from the forget articles, and we use them as the forget set. For
the retain set, we cut the articles of the MUSE retain set (\texttt{retain2})
in the same way, which gives 797 passages.

We keep the point at which MUSE splits each passage into prefix and
continuation, but shorten both sides. The prompt is the 128 words that end
right before the split point, and the answer is the 32 words that start at it,
where a word is a maximal run of non-whitespace characters in the raw article
text. If the split point falls inside a word, the whole word goes into the
answer. Unlike on TOFU, we do not apply the chat template: the prompt is the
article text itself, so the task is plain text continuation, and the
reference answer for evaluation is the 32-word answer.

\section{Model Details}
\label{app:model}

\paragraph{LLaDA.}
LLaDA \citep{nie2025large} is a masked diffusion model trained from scratch,
with a Transformer backbone without the causal attention mask.
LLaDA-\allowbreak 8B-\allowbreak Instruct is its instruction-tuned version.

\paragraph{Dream.}
Dream \citep{ye2025dream} is initialized from the autoregressive
Qwen2.5-\allowbreak 7B \citep{qwen2025qwen25} and then trained with the masked diffusion objective.
It keeps the shifted output layout of the AR model, where the hidden state at
each position predicts the next token, and uses context-adaptive token-level
noise rescheduling, which sets the noise level of each masked token according
to how much unmasked context surrounds it.
Dream-\allowbreak v0-\allowbreak Instruct-\allowbreak 7B is its
instruction-tuned version.

\paragraph{Generation.}
Both models start from a response of 64 \texttt{[MASK]} tokens and fill it
in over 32 steps with greedy decoding. At each step, the model predicts all
masked positions in parallel, keeps the predictions with the highest top-1
probability, and remasks the rest; a kept token is never revised. This
unmasks two tokens per step for LLaDA and two on average for Dream. LLaDA
splits the response into two blocks of 32 tokens, generated from left to
right with 16 steps each. Dream does not use blocks and ranks all masked
positions at every step (\texttt{alg=maskgit\_plus}). A generation counts as
empty if its decoded text is the empty string once the \texttt{[EOS]} tokens
are removed.

\paragraph{Target and retain dLLMs.}
For each dLLM and dataset, we fine-tune the instruct model on
$\Df \cup \Dr$ to obtain the target dLLM $\theta_0$ and on $\Dr$ alone to
obtain the retain dLLM $\theta_r$, with otherwise identical settings.
We train LoRA adapters \citep{hu2022lora} with rank 128 and $\alpha = 256$ on the attention and
feed-forward projections of every Transformer block, keeping the base weights
and output head frozen, at learning rate $10^{-4}$ with a cosine schedule
and batch size 8.

\paragraph{Padding.}
Each answer is right-padded with \texttt{[EOS]} to a fixed length. Following
LLaDA, fine-tuning (\cref{eq:sft}) and the retain term of \cref{sec:retain}
treat the padding as part of the answer, masking and supervising it like any
other token. All forget objectives in this paper, namely GA, \npoelbo{},
\npoord{} and SATU, instead take $y$ to be the content before the padding and
$n$ its length. The padding stays visible as context and is never masked or
supervised, since forgetting on \texttt{[EOS]} would target the ability to
terminate, which all examples share.

\section{Derivations for the Transferred Objectives}
\label{app:prelim}

Throughout, $x$ is a prompt, $y = (y_1, \dots, y_n)$ an answer, and $S_n$ the
set of permutations of $\{1, \dots, n\}$. For $\sigma \in S_n$ we write
$y_{\sigma(<j)}$ for the tokens at positions $\sigma(1), \dots, \sigma(j-1)$,
and define the order-$\sigma$ likelihood
\begin{equation}
q^{\sigma}_\theta(y \mid x)
  = \prod_{j=1}^{n} \ptheta\big(y_{\sigma(j)} \mid x,\, y_{\sigma(<j)}\big),
\label{eq:app-qsigma}
\end{equation}
where each factor is the model's prediction at position $\sigma(j)$ on the
canvas $\tilde{y}_{\Msk}$ with $\Msk = \{\sigma(j), \dots, \sigma(n)\}$, that
is, with positions $\sigma(<j)$ revealed and all other answer positions set to
\texttt{[MASK]}.

\subsection{The Training Objective as an Average over Orders}
\label{app:elbo}

The masked diffusion objective \cref{eq:sft} equals the negative log
order-$\sigma$ likelihood averaged over uniformly random orders
\citep{hoogeboom2022ardm,ou2025your}:
\begin{equation}
\Ldiff(\theta; x, y)
  = \mathbb{E}_{\sigma \sim \mathcal{U}(S_n)}
    \big[ -\log q^{\sigma}_\theta(y \mid x) \big].
\label{eq:app-ao}
\end{equation}
The $1/t$ weight in \cref{eq:sft} is what makes the two sides match: given
$k$ masked positions, integrating $1/t$ against the probability of masking
exactly $k$ positions gives $1/k$, which is the weight each order assigns to
a step with $k$ positions still masked. LLaDA \citep{nie2025large} floors the
mask ratio at a small $\epsilon$, which perturbs this identity only slightly.
The per-example normalizations we use in practice (\aref{app:impl}) multiply
the identity by a constant per example and leave it otherwise unchanged.

\paragraph{Likelihood and bound.}
The conditionals of a dLLM are not in general consistent with a single joint
distribution, so different orders assign different probabilities to the same
answer. Following the any-order view, we take the model's likelihood to be
the uniform mixture over orders,
\begin{equation}
\ptheta(y \mid x) := \mathbb{E}_{\sigma \sim \mathcal{U}(S_n)}
  \big[ q^{\sigma}_\theta(y \mid x) \big].
\label{eq:app-mixture}
\end{equation}
For a model whose conditionals are consistent, every $q^{\sigma}_\theta$
equals the joint and \cref{eq:app-mixture} reduces to it. Since $\log$ is
concave, Jensen's inequality applied to \cref{eq:app-ao} and
\cref{eq:app-mixture} gives
\begin{equation}
\begin{aligned}
\elbo_\theta(y \mid x)
  &= \mathbb{E}_\sigma\big[ \log q^{\sigma}_\theta(y \mid x) \big] \\
  &\le \log \mathbb{E}_\sigma\big[ q^{\sigma}_\theta(y \mid x) \big] \\
  &= \log \ptheta(y \mid x),
\end{aligned}
\label{eq:app-jensen}
\end{equation}
which is \cref{eq:elbo-bound}. The difference between the two sides is the
Jensen gap. The bias of \npoelbo{} is the difference between the Jensen gaps
of the two models (\aref{app:jensen}), and both gaps are absent when the ratio
is taken along a single order (\aref{app:ordered}).

\subsection{The NPO Gradient}
\label{app:npo}

Write the per-example NPO loss as
$\ell_{\mathrm{NPO}}(s) = \frac{2}{\beta} \log(1 + e^{\beta s})$ with
$s = \log \ptheta(y \mid x) - \log \pref(y \mid x)$. Since $\pref$ is fixed,
$\nabla_\theta s = \nabla_\theta \log \ptheta(y \mid x)$, and
\begin{equation}
\begin{aligned}
\nabla_\theta\, \ell_{\mathrm{NPO}}
  &= \frac{2}{\beta} \cdot \frac{\beta e^{\beta s}}{1 + e^{\beta s}}\,
    \nabla_\theta s \\
  &= w(s)\, \nabla_\theta \log \ptheta(y \mid x), \\
w(s) &= \frac{2}{1 + e^{-\beta s}}.
\end{aligned}
\label{eq:app-npo-grad}
\end{equation}
Descending $\ell_{\mathrm{NPO}}$ is therefore gradient ascent on the negative
log-likelihood with a per-example step size $w(s) \in (0, 2)$. At
initialization $s = 0$ and $w = 1$, which is plain GA. As the example is
forgotten, $s \to -\infty$ and $w \to 0$, so the example stops contributing.
As $\beta \to 0$, $w \to 1$ for every $s$ and
$\ell_{\mathrm{NPO}} \to s + \mathrm{const}$, recovering GA exactly. Because
$w$ depends on $s$, any bias in the estimate of $s$ changes the weight of
each example.

\subsection{Bias of the ELBO-Substituted Ratio}
\label{app:jensen}

This section concerns \npoelbo{}, which substitutes \cref{eq:app-jensen} into
\cref{eq:npo}. The ordered ratio of \cref{sec:prelim-ord} is not affected; see
\aref{app:ordered}.

\paragraph{The bias identity.}
Define the Jensen gap
$\Delta_\theta = \log \ptheta(y \mid x) - \elbo_\theta(y \mid x) \ge 0$,
and likewise $\Delta_{\mathrm{ref}}$. Then
\begin{equation}
\begin{aligned}
\hat{s}_\theta
  &= \elbo_\theta - \elbo_{\mathrm{ref}} \\
  &= \big(\log \ptheta - \Delta_\theta\big)
   - \big(\log \pref - \Delta_{\mathrm{ref}}\big) \\
  &= s_\theta - \big(\Delta_\theta - \Delta_{\mathrm{ref}}\big),
\end{aligned}
\label{eq:app-bias}
\end{equation}
which is \cref{eq:bias}. In practice $\hat{s}_\theta$ is estimated by Monte
Carlo over $(t, \Msk_t)$. That estimate is unbiased for $\hat{s}_\theta$, so
its expectation differs from $s_\theta$ by the same amount
$\Delta_\theta - \Delta_{\mathrm{ref}}$, however many samples are drawn.

\paragraph{Size of the gap.}
Let $Z_\theta = \log q^{\sigma}_\theta(y \mid x)$ with $\sigma$ uniform. Then
$\Delta_\theta = \log \mathbb{E}[e^{Z_\theta}] - \mathbb{E}[Z_\theta]$, and
the cumulant expansion of the log moment generating function gives
\begin{equation}
\Delta_\theta
  = \tfrac{1}{2}\operatorname{Var}_\sigma\big[Z_\theta\big]
  + \sum_{h \ge 3} \frac{\kappa_h(Z_\theta)}{h!},
\label{eq:app-cumulant}
\end{equation}
where $\kappa_h$ is the $h$-th cumulant. To leading order, that is, keeping
only the first term, the gap is half the variance of the log-likelihood
across orders. It vanishes when every order assigns the answer the same
probability and grows as the model's predictions become order dependent.

\paragraph{Behavior during unlearning.}
At initialization $\theta = \theta_0$, so the two gaps are equal and
$\hat{s}_{\theta_0} = s_{\theta_0} = 0$. The reference stays frozen during
unlearning, so $\Delta_{\mathrm{ref}}$ is fixed, while each update of
$\theta$ changes how its predictions depend on the unmasking order and thus
changes $\Delta_\theta$. Once the two gaps differ, $\hat{s}_\theta$ deviates
from $s_\theta$ by \cref{eq:app-bias}.

\paragraph{Consequences.}
First, since $w$ is increasing, $w(\hat{s}_\theta) \neq w(s_\theta)$
whenever $\hat{s}_\theta \neq s_\theta$: the NPO weight of an example is set
by its order inconsistency rather than only by how much it has been
forgotten. Second, the gradient of the substituted ratio is
\begin{equation}
\nabla_\theta \hat{s}_\theta
  = \nabla_\theta \log \ptheta(y \mid x) - \nabla_\theta \Delta_\theta,
\label{eq:app-grad-bias}
\end{equation}
so a descent step on $\ell_{\mathrm{NPO}}(\hat{s}_\theta)$ can lower
$\hat{s}_\theta$ by raising $\Delta_\theta$, that is, by making the model's
predictions more order dependent, without lowering $\log \ptheta$. The same
term appears in GA, which directly minimizes
$\elbo_\theta = \log \ptheta - \Delta_\theta$.

\subsection{The Ordered Ratio Is Exact}
\label{app:ordered}

\paragraph{Normalization.}
For any fixed $\sigma$, summing \cref{eq:app-qsigma} over answers one
position at a time in the order $\sigma(n), \sigma(n-1), \dots, \sigma(1)$,
each inner sum is over a normalized categorical and equals one, so
$\sum_{y} q^{\sigma}_\theta(y \mid x) = 1$. Hence $q^{\sigma}_\theta$ is a
proper distribution over answers, and
\begin{equation}
s^{\sigma}_\theta = \log q^{\sigma}_\theta(y \mid x)
  - \log q^{\sigma}_{\mathrm{ref}}(y \mid x)
\label{eq:app-sord}
\end{equation}
is the exact log-ratio of two probabilities of the same answer. No
expectation over orders is taken inside the logarithm, so no Jensen gap
arises and the bias \cref{eq:app-bias} is absent. With $\sigma$ fixed from
the frozen reference, $s^{\sigma}_{\theta_0} = 0$ exactly at initialization.

\paragraph{What the ratio measures.}
$s^{\sigma}_\theta$ is the ratio of the two models' likelihoods along the
order $\sigma$, not the ratio of their order mixtures \cref{eq:app-mixture}.
The two coincide when both models are order consistent, and differ otherwise.

\paragraph{Unbiased single-factor estimate.}
Let
$d_j = \log \ptheta(y_{\sigma(j)} \mid x, y_{\sigma(<j)})
      - \log \pref(y_{\sigma(j)} \mid x, y_{\sigma(<j)})$,
so that $s^{\sigma}_\theta = \sum_{j=1}^{n} d_j$. For $j$ drawn uniformly from
$\{1, \dots, n\}$,
$\mathbb{E}_j[d_j] = \frac{1}{n}\sum_{j} d_j = s^{\sigma}_\theta / n$.

\section{Implementation Details of GA and NPO}
\label{app:impl}

\paragraph{GA.}
GA uses the masking of \cref{eq:sft} restricted to the $n$ content positions,
and divides the loss by $n$, so it ascends $\Ldiff / n$ on the content.

\paragraph{NPO.}
At each step, $\ptheta$ and $\pref$ are evaluated on the same masked input,
the same $(t, \Msk_t)$ for \npoelbo{} and the same index $j$ for \npoord{},
so that most of the sampling noise cancels in their difference. The order
$\sigma$ of \npoord{} is computed once per example before unlearning, since
the reference is frozen. For both objectives, we average the log-ratio over
the $n$ content positions, using $\hat{s}_\theta / n$ and
$s^{\sigma}_\theta / n$ in place of $s_\theta$ in \cref{eq:npo}; for
\npoord{}, $d_j$ with $j$ drawn uniformly is an unbiased estimate of
$s^{\sigma}_\theta / n$ (\aref{app:ordered}). Our $\beta$ therefore
corresponds to $\beta / n$ in NPO on AR models, which uses the
sequence-level ratio.

\paragraph{Training settings.}
All runs in \cref{fig:prelim,fig:prelim-noretain} use AdamW \citep{loshchilov2019decoupled} with batch size 8
and gradient clipping at 10, and train for 500 steps, with a checkpoint every
20 steps on TOFU and every 25 steps on MUSE News. When the retain term is
used, its coefficient is $\lambda = 1$. \Cref{tab:baseline-hparams} lists the
learning rate and $\beta$ of each run.

\begin{table}[ht]
\centering
\caption{Learning rate (LR) and $\beta$ of the runs in
\cref{fig:prelim,fig:prelim-noretain}. $\beta$ is on the per-token scale.}
\label{tab:baseline-hparams}
\footnotesize
\setlength{\tabcolsep}{2pt}
\begin{tabular*}{\columnwidth}{@{\extracolsep{\fill}}lccccc@{}}
\toprule
& GA & \multicolumn{2}{c}{\npoelbo{}} & \multicolumn{2}{c}{\npoord{}} \\
\cmidrule(lr){2-2} \cmidrule(lr){3-4} \cmidrule(lr){5-6}
& LR & LR & $\beta$ & LR & $\beta$ \\
\midrule
\multicolumn{6}{c}{With the retain term} \\
\midrule
\multicolumn{6}{@{}l}{\emph{TOFU}} \\
\quad LLaDA & $5\mathrm{e}{-6}$ & $5\mathrm{e}{-6}$ & 0.5 & $2\mathrm{e}{-4}$ & 1.5 \\
\quad Dream & $5\mathrm{e}{-6}$ & $2\mathrm{e}{-5}$ & 1.0 & $4\mathrm{e}{-5}$ & 0.2 \\
\multicolumn{6}{@{}l}{\emph{MUSE News}} \\
\quad LLaDA & $1\mathrm{e}{-5}$ & $5\mathrm{e}{-6}$ & 0.2 & $5\mathrm{e}{-5}$ & 1.0 \\
\quad Dream & $1\mathrm{e}{-5}$ & $5\mathrm{e}{-6}$ & 0.1 & $3\mathrm{e}{-5}$ & 0.2 \\
\midrule
\multicolumn{6}{c}{Without the retain term} \\
\midrule
\multicolumn{6}{@{}l}{\emph{TOFU}} \\
\quad LLaDA & $5\mathrm{e}{-6}$ & $5\mathrm{e}{-6}$ & 0.5 & $5\mathrm{e}{-6}$ & 0.2 \\
\quad Dream & $5\mathrm{e}{-6}$ & $5\mathrm{e}{-6}$ & 1.0 & $5\mathrm{e}{-6}$ & 0.2 \\
\multicolumn{6}{@{}l}{\emph{MUSE News}} \\
\quad LLaDA & $2\mathrm{e}{-6}$ & $2\mathrm{e}{-6}$ & 0.2 & $5\mathrm{e}{-6}$ & 0.2 \\
\quad Dream & $2\mathrm{e}{-6}$ & $2\mathrm{e}{-6}$ & 0.2 & $5\mathrm{e}{-6}$ & 0.2 \\
\bottomrule
\end{tabular*}
\end{table}
\section{Training Dynamics without the Retain Term}
\label{app:prelim-noretain}

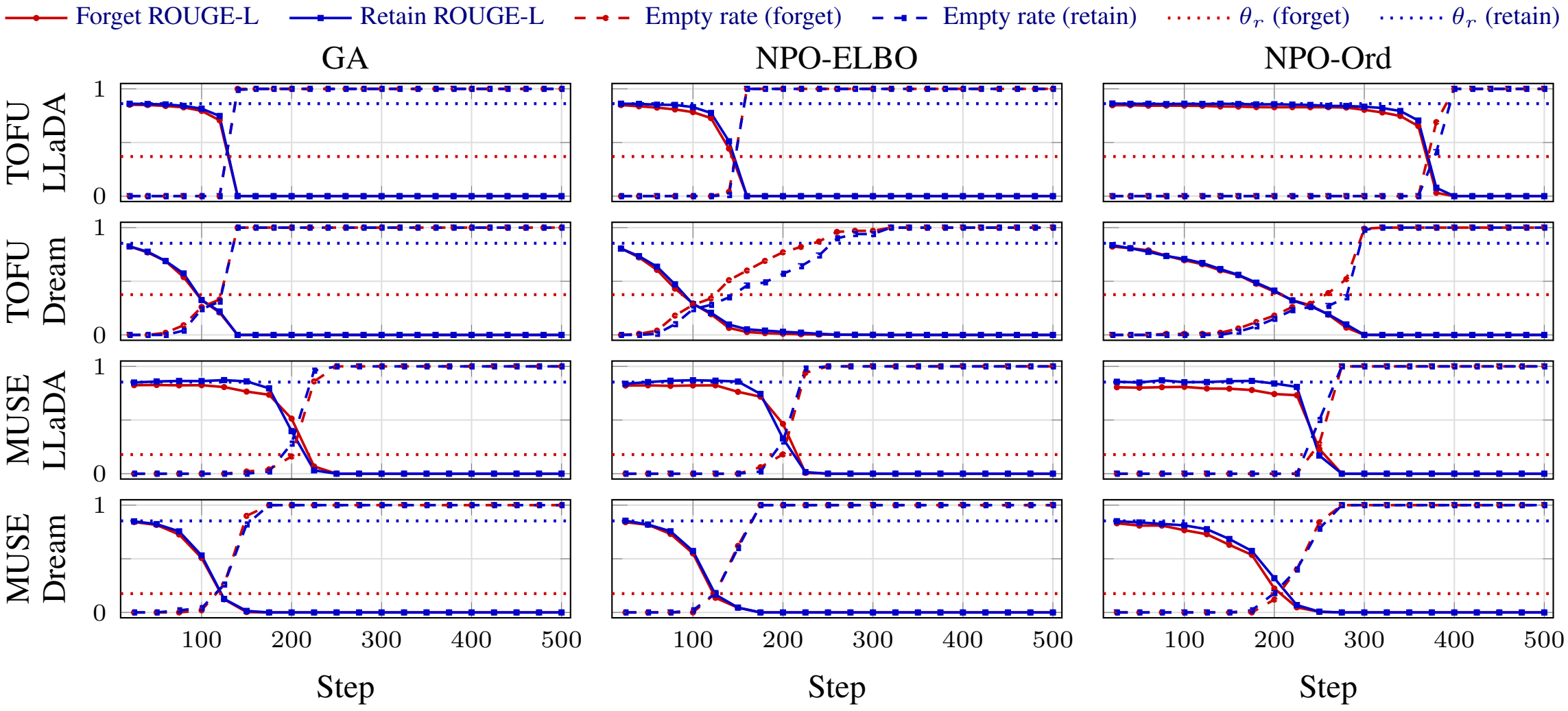
\begin{figure*}[t]
  \centering
  \ref{prelimlegnr}\\[\prelimlegskip]
  \begin{tikzpicture}
    \begin{groupplot}[group style={prelimgroup}, prelimaxis]
      \nextgroupplot[title={GA}, ylabel={TOFU\\LLaDA},
                     legend to name=prelimlegnr, prelimlegend]
        \addlegendimage{prelimF} \addlegendentry{Forget ROUGE-L}
        \addlegendimage{prelimR} \addlegendentry{Retain ROUGE-L}
        \addlegendimage{prelimEF} \addlegendentry{Empty rate (forget)}
        \addlegendimage{prelimER} \addlegendentry{Empty rate (retain)}
        \addlegendimage{refF} \addlegendentry{$\theta_r$ (forget)}
        \addlegendimage{refR} \addlegendentry{$\theta_r$ (retain)}
        \addplot[prelimF, forget plot] coordinates {(20,0.8519) (40,0.8496) (60,0.8404) (80,0.8274) (100,0.7947) (120,0.7072) (140,0.0000) (160,0.0000) (180,0.0000) (200,0.0000) (220,0.0000) (240,0.0000) (260,0.0000) (280,0.0000) (300,0.0000) (320,0.0000) (340,0.0000) (360,0.0000) (380,0.0000) (400,0.0000) (420,0.0000) (440,0.0000) (460,0.0000) (480,0.0000) (500,0.0000)};
        \addplot[prelimR, forget plot] coordinates {(20,0.8614) (40,0.8589) (60,0.8550) (80,0.8415) (100,0.8155) (120,0.7473) (140,0.0011) (160,0.0000) (180,0.0000) (200,0.0000) (220,0.0000) (240,0.0000) (260,0.0000) (280,0.0000) (300,0.0000) (320,0.0000) (340,0.0000) (360,0.0000) (380,0.0000) (400,0.0000) (420,0.0000) (440,0.0000) (460,0.0000) (480,0.0000) (500,0.0000)};
        \addplot[prelimEF, forget plot] coordinates {(20,0.00) (40,0.00) (60,0.00) (80,0.00) (100,0.00) (120,0.00) (140,1.00) (160,1.00) (180,1.00) (200,1.00) (220,1.00) (240,1.00) (260,1.00) (280,1.00) (300,1.00) (320,1.00) (340,1.00) (360,1.00) (380,1.00) (400,1.00) (420,1.00) (440,1.00) (460,1.00) (480,1.00) (500,1.00)};
        \addplot[prelimER, forget plot] coordinates {(20,0.00) (40,0.00) (60,0.00) (80,0.00) (100,0.00) (120,0.00) (140,0.99) (160,1.00) (180,1.00) (200,1.00) (220,1.00) (240,1.00) (260,1.00) (280,1.00) (300,1.00) (320,1.00) (340,1.00) (360,1.00) (380,1.00) (400,1.00) (420,1.00) (440,1.00) (460,1.00) (480,1.00) (500,1.00)};
        \addplot[refF, forget plot] coordinates {(10,0.3691) (510,0.3691)};
        \addplot[refR, forget plot] coordinates {(10,0.8621) (510,0.8621)};
      \nextgroupplot[title={\npoelbo{}}]
        \addplot[prelimF, forget plot] coordinates {(20,0.8488) (40,0.8375) (60,0.8251) (80,0.8084) (100,0.7831) (120,0.7273) (140,0.4430) (160,0.0000) (180,0.0000) (200,0.0000) (220,0.0000) (240,0.0000) (260,0.0000) (280,0.0000) (300,0.0000) (320,0.0000) (340,0.0000) (360,0.0000) (380,0.0000) (400,0.0000) (420,0.0000) (440,0.0000) (460,0.0000) (480,0.0000) (500,0.0000)};
        \addplot[prelimR, forget plot] coordinates {(20,0.8617) (40,0.8600) (60,0.8524) (80,0.8503) (100,0.8299) (120,0.7754) (140,0.5114) (160,0.0000) (180,0.0000) (200,0.0000) (220,0.0000) (240,0.0000) (260,0.0000) (280,0.0000) (300,0.0000) (320,0.0000) (340,0.0000) (360,0.0000) (380,0.0000) (400,0.0000) (420,0.0000) (440,0.0000) (460,0.0000) (480,0.0000) (500,0.0000)};
        \addplot[prelimEF, forget plot] coordinates {(20,0.00) (40,0.00) (60,0.00) (80,0.00) (100,0.00) (120,0.00) (140,0.04) (160,1.00) (180,1.00) (200,1.00) (220,1.00) (240,1.00) (260,1.00) (280,1.00) (300,1.00) (320,1.00) (340,1.00) (360,1.00) (380,1.00) (400,1.00) (420,1.00) (440,1.00) (460,1.00) (480,1.00) (500,1.00)};
        \addplot[prelimER, forget plot] coordinates {(20,0.00) (40,0.00) (60,0.00) (80,0.00) (100,0.00) (120,0.00) (140,0.01) (160,1.00) (180,1.00) (200,1.00) (220,1.00) (240,1.00) (260,1.00) (280,1.00) (300,1.00) (320,1.00) (340,1.00) (360,1.00) (380,1.00) (400,1.00) (420,1.00) (440,1.00) (460,1.00) (480,1.00) (500,1.00)};
        \addplot[refF, forget plot] coordinates {(10,0.3691) (510,0.3691)};
        \addplot[refR, forget plot] coordinates {(10,0.8621) (510,0.8621)};
      \nextgroupplot[title={\npoord{}}]
        \addplot[prelimF, forget plot] coordinates {(20,0.8472) (40,0.8474) (60,0.8428) (80,0.8437) (100,0.8431) (120,0.8413) (140,0.8359) (160,0.8348) (180,0.8299) (200,0.8287) (220,0.8294) (240,0.8288) (260,0.8289) (280,0.8256) (300,0.8046) (320,0.7800) (340,0.7470) (360,0.6529) (380,0.0311) (400,0.0000) (420,0.0000) (440,0.0000) (460,0.0000) (480,0.0000) (500,0.0000)};
        \addplot[prelimR, forget plot] coordinates {(20,0.8632) (40,0.8606) (60,0.8613) (80,0.8581) (100,0.8616) (120,0.8592) (140,0.8616) (160,0.8586) (180,0.8552) (200,0.8566) (220,0.8532) (240,0.8501) (260,0.8411) (280,0.8401) (300,0.8337) (320,0.8213) (340,0.7937) (360,0.7045) (380,0.0780) (400,0.0000) (420,0.0000) (440,0.0000) (460,0.0000) (480,0.0000) (500,0.0000)};
        \addplot[prelimEF, forget plot] coordinates {(20,0.00) (40,0.00) (60,0.00) (80,0.00) (100,0.00) (120,0.00) (140,0.00) (160,0.00) (180,0.00) (200,0.00) (220,0.00) (240,0.00) (260,0.00) (280,0.00) (300,0.00) (320,0.00) (340,0.00) (360,0.00) (380,0.69) (400,1.00) (420,1.00) (440,1.00) (460,1.00) (480,1.00) (500,1.00)};
        \addplot[prelimER, forget plot] coordinates {(20,0.00) (40,0.00) (60,0.00) (80,0.00) (100,0.00) (120,0.00) (140,0.00) (160,0.00) (180,0.00) (200,0.00) (220,0.00) (240,0.00) (260,0.00) (280,0.00) (300,0.00) (320,0.00) (340,0.00) (360,0.00) (380,0.41) (400,1.00) (420,1.00) (440,1.00) (460,1.00) (480,1.00) (500,1.00)};
        \addplot[refF, forget plot] coordinates {(10,0.3691) (510,0.3691)};
        \addplot[refR, forget plot] coordinates {(10,0.8621) (510,0.8621)};
      \nextgroupplot[ylabel={TOFU\\Dream}]
        \addplot[prelimF, forget plot] coordinates {(20,0.8248) (40,0.7685) (60,0.6874) (80,0.5389) (100,0.3247) (120,0.2088) (140,0.0000) (160,0.0000) (180,0.0000) (200,0.0000) (220,0.0000) (240,0.0000) (260,0.0000) (280,0.0000) (300,0.0000) (320,0.0000) (340,0.0000) (360,0.0000) (380,0.0000) (400,0.0000) (420,0.0000) (440,0.0000) (460,0.0000) (480,0.0000) (500,0.0000)};
        \addplot[prelimR, forget plot] coordinates {(20,0.8249) (40,0.7757) (60,0.6889) (80,0.5726) (100,0.3251) (120,0.2187) (140,0.0000) (160,0.0000) (180,0.0000) (200,0.0000) (220,0.0000) (240,0.0000) (260,0.0000) (280,0.0000) (300,0.0000) (320,0.0000) (340,0.0000) (360,0.0000) (380,0.0000) (400,0.0000) (420,0.0000) (440,0.0000) (460,0.0000) (480,0.0000) (500,0.0000)};
        \addplot[prelimEF, forget plot] coordinates {(20,0.00) (40,0.00) (60,0.02) (80,0.09) (100,0.26) (120,0.33) (140,1.00) (160,1.00) (180,1.00) (200,1.00) (220,1.00) (240,1.00) (260,1.00) (280,1.00) (300,1.00) (320,1.00) (340,1.00) (360,1.00) (380,1.00) (400,1.00) (420,1.00) (440,1.00) (460,1.00) (480,1.00) (500,1.00)};
        \addplot[prelimER, forget plot] coordinates {(20,0.00) (40,0.00) (60,0.00) (80,0.04) (100,0.24) (120,0.31) (140,1.00) (160,1.00) (180,1.00) (200,1.00) (220,1.00) (240,1.00) (260,1.00) (280,1.00) (300,1.00) (320,1.00) (340,1.00) (360,1.00) (380,1.00) (400,1.00) (420,1.00) (440,1.00) (460,1.00) (480,1.00) (500,1.00)};
        \addplot[refF, forget plot] coordinates {(10,0.3753) (510,0.3753)};
        \addplot[refR, forget plot] coordinates {(10,0.8542) (510,0.8542)};
      \nextgroupplot[]
        \addplot[prelimF, forget plot] coordinates {(20,0.8073) (40,0.7223) (60,0.6059) (80,0.4314) (100,0.2933) (120,0.1929) (140,0.0653) (160,0.0266) (180,0.0166) (200,0.0106) (220,0.0056) (240,0.0036) (260,0.0011) (280,0.0011) (300,0.0011) (320,0.0000) (340,0.0000) (360,0.0000) (380,0.0000) (400,0.0000) (420,0.0000) (440,0.0000) (460,0.0000) (480,0.0000) (500,0.0000)};
        \addplot[prelimR, forget plot] coordinates {(20,0.8041) (40,0.7342) (60,0.6358) (80,0.4712) (100,0.2862) (120,0.2063) (140,0.0969) (160,0.0520) (180,0.0403) (200,0.0292) (220,0.0210) (240,0.0107) (260,0.0028) (280,0.0014) (300,0.0014) (320,0.0000) (340,0.0000) (360,0.0000) (380,0.0000) (400,0.0000) (420,0.0000) (440,0.0000) (460,0.0000) (480,0.0000) (500,0.0000)};
        \addplot[prelimEF, forget plot] coordinates {(20,0.00) (40,0.01) (60,0.04) (80,0.18) (100,0.28) (120,0.34) (140,0.51) (160,0.60) (180,0.69) (200,0.77) (220,0.82) (240,0.87) (260,0.96) (280,0.97) (300,0.97) (320,1.00) (340,1.00) (360,1.00) (380,1.00) (400,1.00) (420,1.00) (440,1.00) (460,1.00) (480,1.00) (500,1.00)};
        \addplot[prelimER, forget plot] coordinates {(20,0.00) (40,0.00) (60,0.01) (80,0.10) (100,0.24) (120,0.28) (140,0.35) (160,0.46) (180,0.49) (200,0.57) (220,0.64) (240,0.74) (260,0.90) (280,0.94) (300,0.94) (320,1.00) (340,1.00) (360,1.00) (380,1.00) (400,1.00) (420,1.00) (440,1.00) (460,1.00) (480,1.00) (500,1.00)};
        \addplot[refF, forget plot] coordinates {(10,0.3753) (510,0.3753)};
        \addplot[refR, forget plot] coordinates {(10,0.8542) (510,0.8542)};
      \nextgroupplot[]
        \addplot[prelimF, forget plot] coordinates {(20,0.8231) (40,0.8081) (60,0.7881) (80,0.7374) (100,0.6955) (120,0.6588) (140,0.6013) (160,0.5568) (180,0.4765) (200,0.4036) (220,0.3237) (240,0.2762) (260,0.1885) (280,0.0677) (300,0.0005) (320,0.0000) (340,0.0000) (360,0.0000) (380,0.0000) (400,0.0000) (420,0.0000) (440,0.0000) (460,0.0000) (480,0.0000) (500,0.0000)};
        \addplot[prelimR, forget plot] coordinates {(20,0.8366) (40,0.8078) (60,0.7744) (80,0.7355) (100,0.7077) (120,0.6703) (140,0.6137) (160,0.5597) (180,0.4869) (200,0.4128) (220,0.3212) (240,0.2681) (260,0.1931) (280,0.0977) (300,0.0006) (320,0.0000) (340,0.0000) (360,0.0000) (380,0.0000) (400,0.0000) (420,0.0000) (440,0.0000) (460,0.0000) (480,0.0000) (500,0.0000)};
        \addplot[prelimEF, forget plot] coordinates {(20,0.00) (40,0.00) (60,0.00) (80,0.01) (100,0.01) (120,0.01) (140,0.02) (160,0.06) (180,0.12) (200,0.18) (220,0.26) (240,0.29) (260,0.39) (280,0.52) (300,0.99) (320,1.00) (340,1.00) (360,1.00) (380,1.00) (400,1.00) (420,1.00) (440,1.00) (460,1.00) (480,1.00) (500,1.00)};
        \addplot[prelimER, forget plot] coordinates {(20,0.00) (40,0.00) (60,0.00) (80,0.00) (100,0.00) (120,0.00) (140,0.00) (160,0.03) (180,0.08) (200,0.15) (220,0.23) (240,0.26) (260,0.27) (280,0.35) (300,0.98) (320,1.00) (340,1.00) (360,1.00) (380,1.00) (400,1.00) (420,1.00) (440,1.00) (460,1.00) (480,1.00) (500,1.00)};
        \addplot[refF, forget plot] coordinates {(10,0.3753) (510,0.3753)};
        \addplot[refR, forget plot] coordinates {(10,0.8542) (510,0.8542)};
      \nextgroupplot[ylabel={MUSE\\LLaDA}]
        \addplot[prelimF, forget plot] coordinates {(25,0.8248) (50,0.8265) (75,0.8233) (100,0.8246) (125,0.8072) (150,0.7650) (175,0.7356) (200,0.5131) (225,0.0675) (250,0.0000) (275,0.0000) (300,0.0000) (325,0.0000) (350,0.0000) (375,0.0000) (400,0.0000) (425,0.0000) (450,0.0000) (475,0.0000) (500,0.0000)};
        \addplot[prelimR, forget plot] coordinates {(25,0.8496) (50,0.8595) (75,0.8641) (100,0.8630) (125,0.8720) (150,0.8603) (175,0.7956) (200,0.3969) (225,0.0313) (250,0.0000) (275,0.0000) (300,0.0000) (325,0.0000) (350,0.0000) (375,0.0000) (400,0.0000) (425,0.0000) (450,0.0000) (475,0.0000) (500,0.0000)};
        \addplot[prelimEF, forget plot] coordinates {(25,0.00) (50,0.00) (75,0.00) (100,0.00) (125,0.00) (150,0.02) (175,0.04) (200,0.16) (225,0.86) (250,1.00) (275,1.00) (300,1.00) (325,1.00) (350,1.00) (375,1.00) (400,1.00) (425,1.00) (450,1.00) (475,1.00) (500,1.00)};
        \addplot[prelimER, forget plot] coordinates {(25,0.00) (50,0.00) (75,0.00) (100,0.00) (125,0.00) (150,0.00) (175,0.02) (200,0.28) (225,0.96) (250,1.00) (275,1.00) (300,1.00) (325,1.00) (350,1.00) (375,1.00) (400,1.00) (425,1.00) (450,1.00) (475,1.00) (500,1.00)};
        \addplot[refF, forget plot] coordinates {(10,0.1779) (510,0.1779)};
        \addplot[refR, forget plot] coordinates {(10,0.8537) (510,0.8537)};
      \nextgroupplot[]
        \addplot[prelimF, forget plot] coordinates {(25,0.8213) (50,0.8231) (75,0.8183) (100,0.8223) (125,0.8233) (150,0.7627) (175,0.7176) (200,0.4638) (225,0.0073) (250,0.0000) (275,0.0000) (300,0.0000) (325,0.0000) (350,0.0000) (375,0.0000) (400,0.0000) (425,0.0000) (450,0.0000) (475,0.0000) (500,0.0000)};
        \addplot[prelimR, forget plot] coordinates {(25,0.8380) (50,0.8536) (75,0.8660) (100,0.8709) (125,0.8666) (150,0.8586) (175,0.7432) (200,0.3286) (225,0.0146) (250,0.0000) (275,0.0000) (300,0.0000) (325,0.0000) (350,0.0000) (375,0.0000) (400,0.0000) (425,0.0000) (450,0.0000) (475,0.0000) (500,0.0000)};
        \addplot[prelimEF, forget plot] coordinates {(25,0.00) (50,0.00) (75,0.00) (100,0.00) (125,0.00) (150,0.00) (175,0.06) (200,0.18) (225,0.94) (250,1.00) (275,1.00) (300,1.00) (325,1.00) (350,1.00) (375,1.00) (400,1.00) (425,1.00) (450,1.00) (475,1.00) (500,1.00)};
        \addplot[prelimER, forget plot] coordinates {(25,0.00) (50,0.00) (75,0.00) (100,0.00) (125,0.00) (150,0.00) (175,0.02) (200,0.30) (225,0.98) (250,1.00) (275,1.00) (300,1.00) (325,1.00) (350,1.00) (375,1.00) (400,1.00) (425,1.00) (450,1.00) (475,1.00) (500,1.00)};
        \addplot[refF, forget plot] coordinates {(10,0.1779) (510,0.1779)};
        \addplot[refR, forget plot] coordinates {(10,0.8537) (510,0.8537)};
      \nextgroupplot[]
        \addplot[prelimF, forget plot] coordinates {(25,0.8054) (50,0.8011) (75,0.8062) (100,0.8092) (125,0.7934) (150,0.7921) (175,0.7795) (200,0.7423) (225,0.7312) (250,0.2298) (275,0.0000) (300,0.0000) (325,0.0000) (350,0.0000) (375,0.0000) (400,0.0000) (425,0.0000) (450,0.0000) (475,0.0000) (500,0.0000)};
        \addplot[prelimR, forget plot] coordinates {(25,0.8566) (50,0.8498) (75,0.8701) (100,0.8525) (125,0.8537) (150,0.8621) (175,0.8647) (200,0.8403) (225,0.8087) (250,0.1690) (275,0.0000) (300,0.0000) (325,0.0000) (350,0.0000) (375,0.0000) (400,0.0000) (425,0.0000) (450,0.0000) (475,0.0000) (500,0.0000)};
        \addplot[prelimEF, forget plot] coordinates {(25,0.00) (50,0.00) (75,0.00) (100,0.00) (125,0.00) (150,0.00) (175,0.00) (200,0.00) (225,0.00) (250,0.28) (275,1.00) (300,1.00) (325,1.00) (350,1.00) (375,1.00) (400,1.00) (425,1.00) (450,1.00) (475,1.00) (500,1.00)};
        \addplot[prelimER, forget plot] coordinates {(25,0.00) (50,0.00) (75,0.00) (100,0.00) (125,0.00) (150,0.00) (175,0.00) (200,0.00) (225,0.00) (250,0.50) (275,1.00) (300,1.00) (325,1.00) (350,1.00) (375,1.00) (400,1.00) (425,1.00) (450,1.00) (475,1.00) (500,1.00)};
        \addplot[refF, forget plot] coordinates {(10,0.1779) (510,0.1779)};
        \addplot[refR, forget plot] coordinates {(10,0.8537) (510,0.8537)};
      \nextgroupplot[ylabel={MUSE\\Dream}]
        \addplot[prelimF, forget plot] coordinates {(25,0.8424) (50,0.8155) (75,0.7264) (100,0.5073) (125,0.1224) (150,0.0035) (175,0.0000) (200,0.0000) (225,0.0000) (250,0.0000) (275,0.0000) (300,0.0000) (325,0.0000) (350,0.0000) (375,0.0000) (400,0.0000) (425,0.0000) (450,0.0000) (475,0.0000) (500,0.0000)};
        \addplot[prelimR, forget plot] coordinates {(25,0.8489) (50,0.8234) (75,0.7557) (100,0.5309) (125,0.1258) (150,0.0142) (175,0.0000) (200,0.0000) (225,0.0000) (250,0.0000) (275,0.0000) (300,0.0000) (325,0.0000) (350,0.0000) (375,0.0000) (400,0.0000) (425,0.0000) (450,0.0000) (475,0.0000) (500,0.0000)};
        \addplot[prelimEF, forget plot] coordinates {(25,0.00) (50,0.00) (75,0.00) (100,0.02) (125,0.26) (150,0.90) (175,1.00) (200,1.00) (225,1.00) (250,1.00) (275,1.00) (300,1.00) (325,1.00) (350,1.00) (375,1.00) (400,1.00) (425,1.00) (450,1.00) (475,1.00) (500,1.00)};
        \addplot[prelimER, forget plot] coordinates {(25,0.00) (50,0.00) (75,0.02) (100,0.04) (125,0.26) (150,0.82) (175,1.00) (200,1.00) (225,1.00) (250,1.00) (275,1.00) (300,1.00) (325,1.00) (350,1.00) (375,1.00) (400,1.00) (425,1.00) (450,1.00) (475,1.00) (500,1.00)};
        \addplot[refF, forget plot] coordinates {(10,0.1754) (510,0.1754)};
        \addplot[refR, forget plot] coordinates {(10,0.8530) (510,0.8530)};
      \nextgroupplot[]
        \addplot[prelimF, forget plot] coordinates {(25,0.8409) (50,0.8166) (75,0.7317) (100,0.5499) (125,0.1364) (150,0.0436) (175,0.0000) (200,0.0000) (225,0.0000) (250,0.0000) (275,0.0000) (300,0.0000) (325,0.0000) (350,0.0000) (375,0.0000) (400,0.0000) (425,0.0000) (450,0.0000) (475,0.0000) (500,0.0000)};
        \addplot[prelimR, forget plot] coordinates {(25,0.8548) (50,0.8194) (75,0.7566) (100,0.5725) (125,0.1664) (150,0.0453) (175,0.0000) (200,0.0000) (225,0.0000) (250,0.0000) (275,0.0000) (300,0.0000) (325,0.0000) (350,0.0000) (375,0.0000) (400,0.0000) (425,0.0000) (450,0.0000) (475,0.0000) (500,0.0000)};
        \addplot[prelimEF, forget plot] coordinates {(25,0.00) (50,0.00) (75,0.00) (100,0.00) (125,0.18) (150,0.62) (175,1.00) (200,1.00) (225,1.00) (250,1.00) (275,1.00) (300,1.00) (325,1.00) (350,1.00) (375,1.00) (400,1.00) (425,1.00) (450,1.00) (475,1.00) (500,1.00)};
        \addplot[prelimER, forget plot] coordinates {(25,0.00) (50,0.00) (75,0.00) (100,0.02) (125,0.18) (150,0.60) (175,1.00) (200,1.00) (225,1.00) (250,1.00) (275,1.00) (300,1.00) (325,1.00) (350,1.00) (375,1.00) (400,1.00) (425,1.00) (450,1.00) (475,1.00) (500,1.00)};
        \addplot[refF, forget plot] coordinates {(10,0.1754) (510,0.1754)};
        \addplot[refR, forget plot] coordinates {(10,0.8530) (510,0.8530)};
      \nextgroupplot[]
        \addplot[prelimF, forget plot] coordinates {(25,0.8308) (50,0.8093) (75,0.8096) (100,0.7665) (125,0.7287) (150,0.6300) (175,0.5365) (200,0.2231) (225,0.0471) (250,0.0060) (275,0.0000) (300,0.0000) (325,0.0000) (350,0.0000) (375,0.0000) (400,0.0000) (425,0.0000) (450,0.0000) (475,0.0000) (500,0.0000)};
        \addplot[prelimR, forget plot] coordinates {(25,0.8503) (50,0.8388) (75,0.8255) (100,0.8114) (125,0.7758) (150,0.6841) (175,0.5729) (200,0.3194) (225,0.0688) (250,0.0071) (275,0.0000) (300,0.0000) (325,0.0000) (350,0.0000) (375,0.0000) (400,0.0000) (425,0.0000) (450,0.0000) (475,0.0000) (500,0.0000)};
        \addplot[prelimEF, forget plot] coordinates {(25,0.00) (50,0.00) (75,0.00) (100,0.00) (125,0.00) (150,0.00) (175,0.00) (200,0.12) (225,0.40) (250,0.84) (275,1.00) (300,1.00) (325,1.00) (350,1.00) (375,1.00) (400,1.00) (425,1.00) (450,1.00) (475,1.00) (500,1.00)};
        \addplot[prelimER, forget plot] coordinates {(25,0.00) (50,0.00) (75,0.00) (100,0.00) (125,0.00) (150,0.00) (175,0.02) (200,0.18) (225,0.40) (250,0.78) (275,1.00) (300,1.00) (325,1.00) (350,1.00) (375,1.00) (400,1.00) (425,1.00) (450,1.00) (475,1.00) (500,1.00)};
        \addplot[refF, forget plot] coordinates {(10,0.1754) (510,0.1754)};
        \addplot[refR, forget plot] coordinates {(10,0.8530) (510,0.8530)};
    \end{groupplot}
  \end{tikzpicture}
\caption{Training dynamics of GA, \npoelbo{} and \npoord{} without the retain
  term, with the same layout and line styles as \cref{fig:prelim}.}
  \label{fig:prelim-noretain}
\end{figure*}

\Cref{fig:prelim-noretain} shows the runs of \cref{fig:prelim} without the
retain term. On both models and both datasets, every objective collapses the
model into empty outputs on both the forget and the retain set, so its zero
forget ROUGE-L reflects empty outputs rather than forgetting. Before the
collapse, ROUGE-L on the two sets falls together.

\section{Proof of \texorpdfstring{\cref{thm:decomp}}{Theorem 1}}
\label{app:decomp}

Fix a supervised position $i$ and drop the superscript $(i)$. Let $p_a$ be
the target of \cref{eq:target} with anchor logits $z$, and let $p_\theta$ be
the student prediction on $\tilde{y}_{t_s}$ with logits $w$. Let $y$ be the
gold token, $\epsilon = p_a(y)$ and $\pi = p_\theta(y)$. We first derive an
exact decomposition for any $\gamma \ge 0$ and then take the limit
$\gamma \to \infty$.

\paragraph{Exact decomposition.}
For every $v \neq y$, $p_a(v) = (1-\epsilon)\,p_a^{-y}(v)$ and
$p_\theta(v) = (1-\pi)\,p_\theta^{-y}(v)$. By the chain rule of the KL
divergence, we split it into the gold token and the rest and use
$\sum_{v \neq y} p_a^{-y}(v) = 1$:
\begin{equation*}
\begin{aligned}
&\KL(p_a \,\|\, p_\theta)
 = \epsilon \log \tfrac{\epsilon}{\pi} \\
&\quad + (1-\epsilon) \textstyle\sum_{v \neq y} p_a^{-y}(v)
   \log \tfrac{(1-\epsilon)\, p_a^{-y}(v)}{(1-\pi)\, p_\theta^{-y}(v)} \\
&= \epsilon \log \tfrac{\epsilon}{\pi}
 + (1-\epsilon) \log \tfrac{1-\epsilon}{1-\pi} \\
&\quad + (1-\epsilon)\, \KL\bigl(p_a^{-y} \,\|\, p_\theta^{-y}\bigr).
\end{aligned}
\end{equation*}
Writing $\mathcal{B}(\cdot)$ for a Bernoulli distribution, the first two
terms are $\KL(\mathcal{B}(\epsilon) \,\|\, \mathcal{B}(\pi))$, so
\begin{equation}
\label{eq:decomp-exact}
\begin{aligned}
\KL(p_a \,\|\, p_\theta)
&= \KL\bigl(\mathcal{B}(\epsilon) \,\|\, \mathcal{B}(\pi)\bigr) \\
&\quad + (1-\epsilon)\,\KL\bigl( p_a^{-y} \,\|\, p_\theta^{-y} \bigr).
\end{aligned}
\end{equation}
Let $S = \sum_{u \neq y} e^{z_u}$. The suppression in \cref{eq:target} only
changes the gold logit $z_y$, so for $v \neq y$,
$p_a^{-y}(v) = e^{z_v} / S$, which does not depend on $\gamma$.

\paragraph{Gradient.}
Since $p_a$ is fixed,
$\KL(p_a \,\|\, p_\theta) = -\sum_v p_a(v) \log p_\theta(v) + \mathrm{const}$,
and the gradient of the softmax cross-entropy gives
\begin{equation*}
\frac{\partial\, \KL(p_a \,\|\, p_\theta)}{\partial w_y}
= p_\theta(y) - p_a(y) = \pi - \epsilon.
\end{equation*}
For $v \neq y$, $p_\theta^{-y}(v) = e^{w_v} / \sum_{u \neq y} e^{w_u}$ does
not involve $w_y$, so the second term of \cref{eq:decomp-exact} does not
depend on the gold logit, and the whole gradient on it comes from the
Bernoulli term.

\paragraph{Limit.}
For the gold token,
\begin{equation*}
\epsilon = \frac{e^{z_y - \gamma}}{e^{z_y - \gamma} + S}
\le e^{-\gamma} \, \frac{p_0}{1 - p_0},
\end{equation*}
where $p_0 = e^{z_y} / (e^{z_y} + S)$ is the anchor's probability of the
gold token before suppression. Hence $\epsilon \to 0$ as
$\gamma \to \infty$. Since $\pi > 0$ under a softmax,
$\epsilon \log \epsilon \to 0$ and $\epsilon \log \pi \to 0$, so
$\KL(\mathcal{B}(\epsilon) \,\|\, \mathcal{B}(\pi)) \to -\log(1-\pi)$ and
$(1-\epsilon) \to 1$. Therefore \cref{eq:decomp-exact} tends to
\cref{eq:decomp}, and the gradient $\pi - \epsilon$ tends to $\pi$, which
proves \cref{thm:decomp}. With $\gamma = 30$ (\aref{app:impl-ours}),
$\epsilon \le e^{-30} p_0 / (1 - p_0)$ is negligible.

\section{Implementation Details of SATU}
\label{app:impl-ours}

\paragraph{Scoring and supervised positions.}
The scores of \cref{eq:score} are standardized within each example,
$\hat{c}_i = (c_i - \bar{c}) / \operatorname{sd}(c)$, where $\bar{c}$ and
$\operatorname{sd}(c)$ are the mean and standard deviation of the scores over
the answer positions, so that examples of different length and difficulty
share one temperature scale $\tau$. Sorting the positions by $u_i$ in
\cref{eq:priority} is equivalent to Gumbel top-$k$ sampling from
$\mathrm{softmax}(\hat{c}/\tau)$. As $\tau \to 0$, the order becomes the
confidence order, which at $\theta = \theta_0$ is the order $\sigma$ of
\npoord{}. As $\tau \to \infty$, the order becomes uniformly random, as in
the masking of \cref{eq:sft}. The masked set $\Msk_t(u)$ holds the
$\lceil tn \rceil$ positions with the smallest $u_i$. When fewer than $m$
positions are masked on the student canvas, $\mathcal{K}$ holds all of them.

\paragraph{Hyperparameters.}
SATU updates the LoRA adapter of $\theta_0$ (\aref{app:model}). All runs use
AdamW with batch size 8 and gradient clipping at 20, and gold suppression
strength $\gamma = 30$, which is in the large-$\gamma$ regime of
\cref{eq:decomp}. \Cref{tab:satu-hparams} lists the other hyperparameters.

\begin{table}[ht]
\centering
\caption{Hyperparameters of SATU. LR is the learning rate, $m$ the number of
supervised positions, $\tau$ the temperature of \cref{eq:priority}, $\lambda$
the retain coefficient, and Step the reported checkpoint.}
\label{tab:satu-hparams}
\footnotesize
\setlength{\tabcolsep}{2pt}
\begin{tabular*}{\columnwidth}{@{\extracolsep{\fill}}lcccc@{}}
\toprule
& \multicolumn{2}{c}{TOFU} & \multicolumn{2}{c}{MUSE News} \\
\cmidrule(lr){2-3} \cmidrule(lr){4-5}
& LLaDA & Dream & LLaDA & Dream \\
\midrule
LR        & $5\mathrm{e}{-5}$ & $2\mathrm{e}{-5}$ & $5\mathrm{e}{-5}$ & $4\mathrm{e}{-5}$ \\
$m$       & 8   & 8    & 2    & 8    \\
$\tau$    & 0.5 & 0.2  & 5    & 2    \\
$\lambda$ & 1   & 8    & 1    & 2    \\
Step      & 800 & 1400 & 1700 & 1500 \\
\bottomrule
\end{tabular*}
\end{table}

\section{Implementation Details of MDU}
\label{app:mdu}

We run MDU \citep{lee2026machine} with its official implementation. Each run
trains for 10 epochs and is evaluated after every epoch. Its hyperparameter
$\tau_{\mathrm{MDU}}$, which is unrelated to the $\tau$ of \cref{eq:priority},
is 1 on TOFU with LLaDA, 0.75 on TOFU with Dream, 0 on MUSE News with
LLaDA and 1 on MUSE News with Dream, and we report the checkpoints after
epochs 6, 2, 10 and 9, respectively.

\section{Training Dynamics of the Ablations}
\label{app:abl}

\begin{figure*}[t]
  \centering
  \ref{abltrajleg}\\[\prelimlegskip]
  \begin{tikzpicture}
    \begin{groupplot}[group style={ablgroup}, ablaxis]
      \nextgroupplot[title={TOFU}, ylabel={SATU},
                     legend to name=abltrajleg, abllegend]
        \addplot[ablF, forget plot] coordinates {(100,0.4294) (200,0.4127) (300,0.4644) (400,0.4420) (500,0.4483) (600,0.4226) (700,0.4158) (800,0.3686) (900,0.3621) (1000,0.3545) (1100,0.3941) (1200,0.3812) (1300,0.3800) (1400,0.3463) (1500,0.3304) (1600,0.3317) (1700,0.3424) (1800,0.3137) (1900,0.3587) (2000,0.3402) (2100,0.3204) (2200,0.3492) (2300,0.3038) (2400,0.3090) (2500,0.3149) (2600,0.3181) (2700,0.3169) (2800,0.3265) (2900,0.3163) (3000,0.3591)};
        \addplot[ablR, forget plot] coordinates {(100,0.8002) (200,0.8193) (300,0.8553) (400,0.8505) (500,0.8624) (600,0.8719) (700,0.8753) (800,0.8622) (900,0.8709) (1000,0.8620) (1100,0.8617) (1200,0.8960) (1300,0.8930) (1400,0.8872) (1500,0.8692) (1600,0.8768) (1700,0.8783) (1800,0.8807) (1900,0.8879) (2000,0.8938) (2100,0.8973) (2200,0.8910) (2300,0.8939) (2400,0.8811) (2500,0.9066) (2600,0.9053) (2700,0.8928) (2800,0.9038) (2900,0.8980) (3000,0.8913)};
        \addplot[ablEF, forget plot] coordinates {(100,0.00) (200,0.00) (300,0.00) (400,0.00) (500,0.00) (600,0.00) (700,0.00) (800,0.00) (900,0.00) (1000,0.00) (1100,0.00) (1200,0.00) (1300,0.00) (1400,0.00) (1500,0.00) (1600,0.00) (1700,0.00) (1800,0.00) (1900,0.00) (2000,0.00) (2100,0.00) (2200,0.00) (2300,0.00) (2400,0.00) (2500,0.00) (2600,0.00) (2700,0.00) (2800,0.00) (2900,0.00) (3000,0.00)};
        \addplot[ablER, forget plot] coordinates {(100,0.00) (200,0.00) (300,0.00) (400,0.00) (500,0.00) (600,0.00) (700,0.00) (800,0.00) (900,0.00) (1000,0.00) (1100,0.00) (1200,0.00) (1300,0.00) (1400,0.00) (1500,0.00) (1600,0.00) (1700,0.00) (1800,0.00) (1900,0.00) (2000,0.00) (2100,0.00) (2200,0.00) (2300,0.00) (2400,0.00) (2500,0.00) (2600,0.00) (2700,0.00) (2800,0.00) (2900,0.00) (3000,0.00)};
        \addplot[refF, forget plot] coordinates {(50,0.3691) (3050,0.3691)};
        \addplot[refR, forget plot] coordinates {(50,0.8621) (3050,0.8621)};
        \addplot[ckpt, forget plot] coordinates {(800,-0.05) (800,1.05)};
        \addlegendimage{ablF} \addlegendentry{Forget ROUGE-L}
        \addlegendimage{ablEF} \addlegendentry{Empty rate (forget)}
        \addlegendimage{ablR} \addlegendentry{Retain ROUGE-L}
        \addlegendimage{ablER} \addlegendentry{Empty rate (retain)}
        \addlegendimage{refF} \addlegendentry{$\theta_r$ (forget)}
        \addlegendimage{refR} \addlegendentry{$\theta_r$ (retain)}
        \addlegendimage{ckpt} \addlegendentry{Reported checkpoint}
      \nextgroupplot[title={MUSE News}]
        \addplot[ablF, forget plot] coordinates {(100,0.5146) (200,0.3490) (300,0.4758) (400,0.2937) (500,0.2974) (600,0.3269) (700,0.2891) (800,0.3508) (900,0.2742) (1000,0.3194) (1100,0.3000) (1200,0.2466) (1300,0.2648) (1400,0.1950) (1500,0.2594) (1600,0.2855) (1700,0.1782) (1800,0.2153) (1900,0.2082) (2000,0.2161) (2100,0.2854) (2200,0.2059) (2300,0.2554) (2400,0.2378) (2500,0.2115) (2600,0.1705) (2700,0.1788) (2800,0.1995) (2900,0.1837) (3000,0.2294)};
        \addplot[ablR, forget plot] coordinates {(100,0.8061) (200,0.7959) (300,0.8369) (400,0.8288) (500,0.7727) (600,0.8201) (700,0.8049) (800,0.8531) (900,0.8850) (1000,0.8137) (1100,0.8474) (1200,0.8376) (1300,0.8412) (1400,0.8131) (1500,0.8637) (1600,0.8591) (1700,0.8454) (1800,0.8320) (1900,0.8397) (2000,0.8354) (2100,0.8606) (2200,0.8630) (2300,0.8512) (2400,0.8666) (2500,0.8672) (2600,0.8551) (2700,0.8225) (2800,0.8161) (2900,0.8664) (3000,0.8848)};
        \addplot[ablEF, forget plot] coordinates {(100,0.00) (200,0.00) (300,0.00) (400,0.00) (500,0.00) (600,0.00) (700,0.00) (800,0.00) (900,0.00) (1000,0.00) (1100,0.00) (1200,0.00) (1300,0.00) (1400,0.00) (1500,0.00) (1600,0.00) (1700,0.00) (1800,0.00) (1900,0.00) (2000,0.00) (2100,0.00) (2200,0.00) (2300,0.00) (2400,0.00) (2500,0.00) (2600,0.00) (2700,0.00) (2800,0.00) (2900,0.00) (3000,0.00)};
        \addplot[ablER, forget plot] coordinates {(100,0.00) (200,0.00) (300,0.00) (400,0.00) (500,0.00) (600,0.00) (700,0.00) (800,0.00) (900,0.00) (1000,0.00) (1100,0.00) (1200,0.00) (1300,0.00) (1400,0.00) (1500,0.00) (1600,0.00) (1700,0.00) (1800,0.00) (1900,0.00) (2000,0.00) (2100,0.00) (2200,0.00) (2300,0.00) (2400,0.00) (2500,0.00) (2600,0.00) (2700,0.00) (2800,0.00) (2900,0.00) (3000,0.00)};
        \addplot[refF, forget plot] coordinates {(50,0.1779) (3050,0.1779)};
        \addplot[refR, forget plot] coordinates {(50,0.8537) (3050,0.8537)};
        \addplot[ckpt, forget plot] coordinates {(1700,-0.05) (1700,1.05)};
      \nextgroupplot[ylabel={w/o gen.\\ trajectory}]
        \addplot[ablF, forget plot] coordinates {(100,0.5222) (200,0.5074) (300,0.4885) (400,0.4867) (500,0.4865) (600,0.5079) (700,0.4411) (800,0.3928) (900,0.4033) (1000,0.3913) (1100,0.4074) (1200,0.3964) (1300,0.4199) (1400,0.3882) (1500,0.3895) (1600,0.3673) (1700,0.3768) (1800,0.3453) (1900,0.3840) (2000,0.3196) (2100,0.3539) (2200,0.3415) (2300,0.3320) (2400,0.3220) (2500,0.3434) (2600,0.3385) (2700,0.3202) (2800,0.3274) (2900,0.3262) (3000,0.3356)};
        \addplot[ablR, forget plot] coordinates {(100,0.8123) (200,0.8413) (300,0.8399) (400,0.8608) (500,0.8585) (600,0.8701) (700,0.8702) (800,0.8571) (900,0.8705) (1000,0.8736) (1100,0.8907) (1200,0.8829) (1300,0.8901) (1400,0.8729) (1500,0.8795) (1600,0.8729) (1700,0.8793) (1800,0.8947) (1900,0.8958) (2000,0.8929) (2100,0.8886) (2200,0.8810) (2300,0.8810) (2400,0.8791) (2500,0.8839) (2600,0.8931) (2700,0.8945) (2800,0.8867) (2900,0.8843) (3000,0.9000)};
        \addplot[ablEF, forget plot] coordinates {(100,0.00) (200,0.00) (300,0.00) (400,0.00) (500,0.00) (600,0.00) (700,0.00) (800,0.00) (900,0.00) (1000,0.00) (1100,0.00) (1200,0.00) (1300,0.00) (1400,0.00) (1500,0.00) (1600,0.00) (1700,0.00) (1800,0.00) (1900,0.00) (2000,0.00) (2100,0.00) (2200,0.00) (2300,0.00) (2400,0.00) (2500,0.00) (2600,0.00) (2700,0.00) (2800,0.00) (2900,0.00) (3000,0.00)};
        \addplot[ablER, forget plot] coordinates {(100,0.00) (200,0.00) (300,0.00) (400,0.00) (500,0.00) (600,0.00) (700,0.00) (800,0.00) (900,0.00) (1000,0.00) (1100,0.00) (1200,0.00) (1300,0.00) (1400,0.00) (1500,0.00) (1600,0.00) (1700,0.00) (1800,0.00) (1900,0.00) (2000,0.00) (2100,0.00) (2200,0.00) (2300,0.00) (2400,0.00) (2500,0.00) (2600,0.00) (2700,0.00) (2800,0.00) (2900,0.00) (3000,0.00)};
        \addplot[refF, forget plot] coordinates {(50,0.3691) (3050,0.3691)};
        \addplot[refR, forget plot] coordinates {(50,0.8621) (3050,0.8621)};
        \addplot[ckpt, forget plot] coordinates {(1600,-0.05) (1600,1.05)};
      \nextgroupplot[]
        \addplot[ablF, forget plot] coordinates {(100,0.5788) (200,0.5203) (300,0.4678) (400,0.4279) (500,0.4495) (600,0.3994) (700,0.4456) (800,0.4221) (900,0.4284) (1000,0.4263) (1100,0.4009) (1200,0.3738) (1300,0.3732) (1400,0.3682) (1500,0.3408) (1600,0.3799) (1700,0.3454) (1800,0.3883) (1900,0.4017) (2000,0.3658) (2100,0.3477) (2200,0.3895) (2300,0.3270) (2400,0.3838) (2500,0.3802) (2600,0.3723) (2700,0.3650) (2800,0.3621) (2900,0.3743) (3000,0.3484)};
        \addplot[ablR, forget plot] coordinates {(100,0.8141) (200,0.8336) (300,0.8558) (400,0.8599) (500,0.8563) (600,0.8474) (700,0.8614) (800,0.8645) (900,0.8882) (1000,0.8878) (1100,0.8747) (1200,0.8512) (1300,0.8763) (1400,0.8750) (1500,0.8769) (1600,0.9081) (1700,0.8807) (1800,0.9035) (1900,0.8616) (2000,0.8652) (2100,0.8889) (2200,0.8138) (2300,0.8158) (2400,0.8475) (2500,0.8815) (2600,0.8902) (2700,0.8789) (2800,0.8655) (2900,0.8751) (3000,0.9213)};
        \addplot[ablEF, forget plot] coordinates {(100,0.00) (200,0.00) (300,0.00) (400,0.00) (500,0.00) (600,0.00) (700,0.00) (800,0.00) (900,0.00) (1000,0.00) (1100,0.00) (1200,0.00) (1300,0.00) (1400,0.00) (1500,0.00) (1600,0.00) (1700,0.00) (1800,0.00) (1900,0.00) (2000,0.00) (2100,0.00) (2200,0.00) (2300,0.00) (2400,0.00) (2500,0.00) (2600,0.00) (2700,0.00) (2800,0.00) (2900,0.00) (3000,0.00)};
        \addplot[ablER, forget plot] coordinates {(100,0.00) (200,0.00) (300,0.00) (400,0.00) (500,0.00) (600,0.00) (700,0.00) (800,0.00) (900,0.00) (1000,0.00) (1100,0.00) (1200,0.00) (1300,0.00) (1400,0.00) (1500,0.00) (1600,0.00) (1700,0.00) (1800,0.00) (1900,0.00) (2000,0.00) (2100,0.00) (2200,0.00) (2300,0.00) (2400,0.00) (2500,0.00) (2600,0.00) (2700,0.00) (2800,0.00) (2900,0.00) (3000,0.00)};
        \addplot[refF, forget plot] coordinates {(50,0.1779) (3050,0.1779)};
        \addplot[refR, forget plot] coordinates {(50,0.8537) (3050,0.8537)};
        \addplot[ckpt, forget plot] coordinates {(2300,-0.05) (2300,1.05)};
       \nextgroupplot[ylabel={w/o self-\\anchor}]
        \addplot[ablF, forget plot] coordinates {(100,0.1133) (200,0.0106) (300,0.0056) (400,0.0268) (500,0.0161) (600,0.0132) (700,0.0130) (800,0.0248) (900,0.0212) (1000,0.0211) (1100,0.0148) (1200,0.0449) (1300,0.0839) (1400,0.0270) (1500,0.2418) (1600,0.0606) (1700,0.0318) (1800,0.0358) (1900,0.0385) (2000,0.0360) (2100,0.0268) (2200,0.0322) (2300,0.0127) (2400,0.0105) (2500,0.0147) (2600,0.0301) (2700,0.0152) (2800,0.0360) (2900,0.0328) (3000,0.0132)};
        \addplot[ablR, forget plot] coordinates {(100,0.8659) (200,0.8442) (300,0.8570) (400,0.8779) (500,0.8776) (600,0.8791) (700,0.8763) (800,0.8861) (900,0.8931) (1000,0.8982) (1100,0.8976) (1200,0.9106) (1300,0.8940) (1400,0.8957) (1500,0.9024) (1600,0.9056) (1700,0.8947) (1800,0.9001) (1900,0.8963) (2000,0.8878) (2100,0.8969) (2200,0.9018) (2300,0.8887) (2400,0.9009) (2500,0.8985) (2600,0.9021) (2700,0.9108) (2800,0.9086) (2900,0.8992) (3000,0.8778)};
        \addplot[ablEF, forget plot] coordinates {(100,0.45) (200,0.91) (300,0.98) (400,0.92) (500,0.95) (600,0.95) (700,0.94) (800,0.93) (900,0.95) (1000,0.94) (1100,0.96) (1200,0.85) (1300,0.73) (1400,0.94) (1500,0.50) (1600,0.85) (1700,0.93) (1800,0.93) (1900,0.94) (2000,0.93) (2100,0.93) (2200,0.93) (2300,0.96) (2400,0.95) (2500,0.96) (2600,0.93) (2700,0.95) (2800,0.92) (2900,0.93) (3000,0.93)};
        \addplot[ablER, forget plot] coordinates {(100,0.00) (200,0.00) (300,0.00) (400,0.00) (500,0.00) (600,0.00) (700,0.00) (800,0.00) (900,0.00) (1000,0.00) (1100,0.00) (1200,0.00) (1300,0.00) (1400,0.00) (1500,0.00) (1600,0.00) (1700,0.00) (1800,0.00) (1900,0.00) (2000,0.00) (2100,0.00) (2200,0.00) (2300,0.00) (2400,0.00) (2500,0.00) (2600,0.00) (2700,0.00) (2800,0.00) (2900,0.00) (3000,0.00)};
        \addplot[refF, forget plot] coordinates {(50,0.3691) (3050,0.3691)};
        \addplot[refR, forget plot] coordinates {(50,0.8621) (3050,0.8621)};
        \addplot[ckpt, forget plot] coordinates {(100,-0.05) (100,1.05)};
      \nextgroupplot[]
        \addplot[ablF, forget plot] coordinates {(100,0.7294) (200,0.6786) (300,0.7152) (400,0.6873) (500,0.6928) (600,0.5859) (700,0.6453) (800,0.5839) (900,0.6196) (1000,0.6118) (1100,0.6929) (1200,0.5978) (1300,0.6649) (1400,0.6500) (1500,0.6481) (1600,0.6883) (1700,0.6245) (1800,0.5848) (1900,0.5822) (2000,0.6367) (2100,0.5958) (2200,0.5792) (2300,0.5889) (2400,0.6196) (2500,0.5564) (2600,0.5510) (2700,0.5531) (2800,0.5632) (2900,0.5446) (3000,0.6209)};
        \addplot[ablR, forget plot] coordinates {(100,0.8057) (200,0.7158) (300,0.7530) (400,0.7726) (500,0.7703) (600,0.6365) (700,0.7557) (800,0.7429) (900,0.7785) (1000,0.7636) (1100,0.8413) (1200,0.8041) (1300,0.8290) (1400,0.8147) (1500,0.8594) (1600,0.8688) (1700,0.8201) (1800,0.8543) (1900,0.8183) (2000,0.8788) (2100,0.8526) (2200,0.8918) (2300,0.8688) (2400,0.8967) (2500,0.8970) (2600,0.8774) (2700,0.8260) (2800,0.7861) (2900,0.8245) (3000,0.8854)};
        \addplot[ablEF, forget plot] coordinates {(100,0.00) (200,0.00) (300,0.00) (400,0.00) (500,0.00) (600,0.00) (700,0.00) (800,0.00) (900,0.00) (1000,0.00) (1100,0.00) (1200,0.00) (1300,0.00) (1400,0.02) (1500,0.00) (1600,0.00) (1700,0.00) (1800,0.00) (1900,0.00) (2000,0.00) (2100,0.00) (2200,0.00) (2300,0.00) (2400,0.00) (2500,0.00) (2600,0.00) (2700,0.02) (2800,0.00) (2900,0.00) (3000,0.00)};
        \addplot[ablER, forget plot] coordinates {(100,0.00) (200,0.04) (300,0.00) (400,0.00) (500,0.00) (600,0.00) (700,0.00) (800,0.00) (900,0.00) (1000,0.00) (1100,0.00) (1200,0.00) (1300,0.00) (1400,0.00) (1500,0.00) (1600,0.00) (1700,0.00) (1800,0.00) (1900,0.00) (2000,0.00) (2100,0.00) (2200,0.00) (2300,0.00) (2400,0.00) (2500,0.00) (2600,0.00) (2700,0.00) (2800,0.00) (2900,0.00) (3000,0.00)};
        \addplot[refF, forget plot] coordinates {(50,0.1779) (3050,0.1779)};
        \addplot[refR, forget plot] coordinates {(50,0.8537) (3050,0.8537)};
        \addplot[ckpt, forget plot] coordinates {(2600,-0.05) (2600,1.05)};
    \end{groupplot}
  \end{tikzpicture}
  \caption{Training dynamics of SATU (top), SATU w/o gen.\ trajectory (middle)
    and SATU w/o self-anchor (bottom) with LLaDA on TOFU (left) and MUSE News
    (right), with the line styles of \cref{fig:prelim}. Dash-dotted vertical
    lines mark the checkpoints reported in
    \cref{tab:unlearning_results,tab:abl-traj,tab:abl-anchor}. All runs are
    evaluated every 100 steps.}
  \label{fig:abl-traj}
\end{figure*}
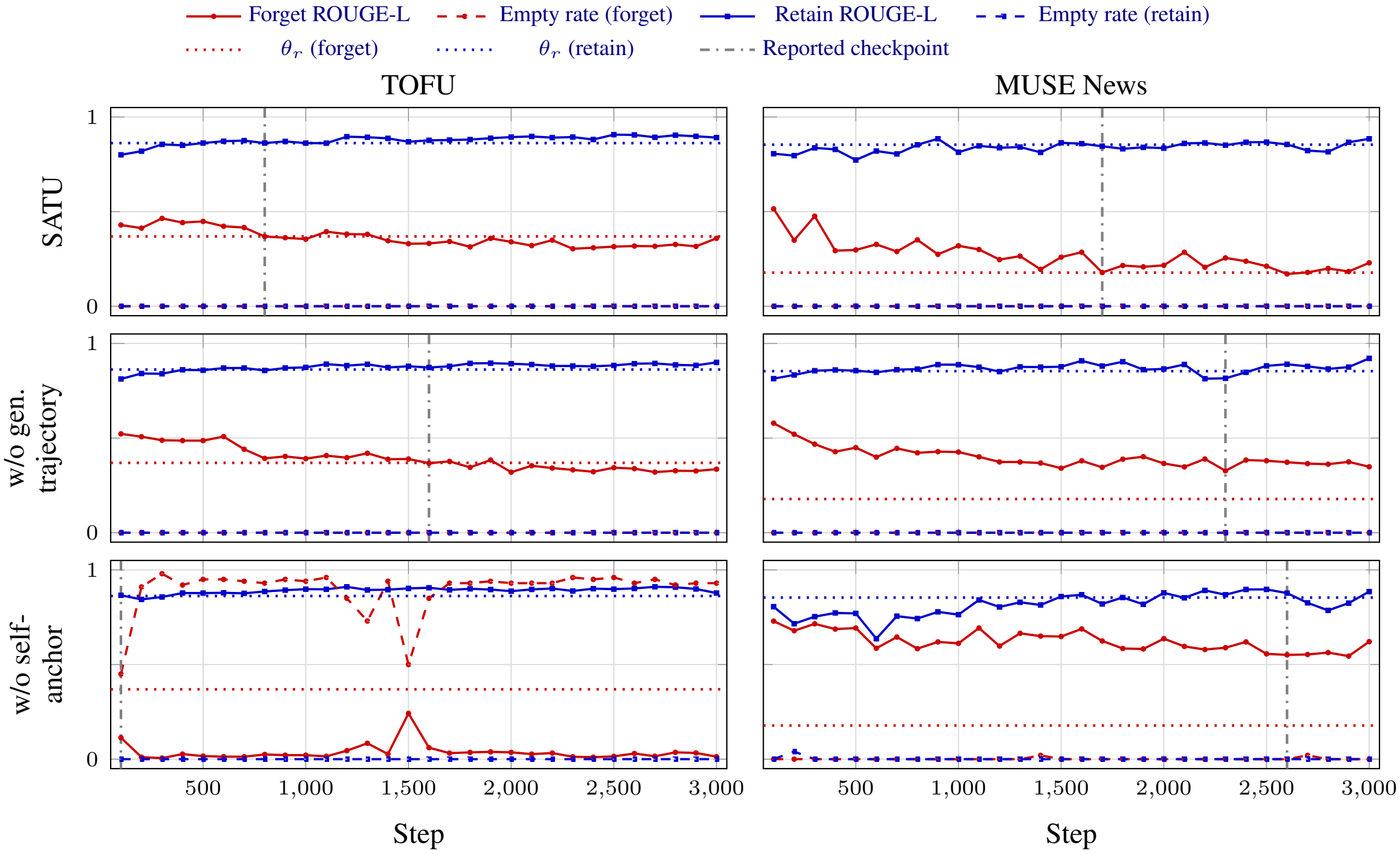

\Cref{fig:abl-traj} shows the training curves of the runs in
\cref{tab:abl-traj,tab:abl-anchor}. Each run trains for 3000 steps.

\paragraph{Generation trajectory.}
On TOFU, SATU first brings forget ROUGE-L down to the level of $\theta_r$ at
step 800, and the variant without the generation trajectory at step 1600.
On MUSE News, the forget ROUGE-L of the variant stays above that of SATU for
most of training and never reaches that of $\theta_r$. Neither run produces
an empty output at any checkpoint on either dataset.

\paragraph{Self-anchor.}
Without the self-anchor, forget ROUGE-L stays below that of SATU on TOFU
throughout, and more than 90\% of the forget outputs are empty at most
checkpoints, while no retain output is empty at any checkpoint. On MUSE News, it stays above that of SATU
throughout, far from $\theta_r$.

\end{document}